%% file: main.tex
\pdfoutput=1
\documentclass[lettersize,journal]{IEEEtran}
\usepackage{amsmath,amsfonts,amssymb}
\usepackage{amsthm}
\usepackage{mathtools}
\usepackage[ruled,vlined,linesnumbered]{algorithm2e}
\usepackage{array}
\usepackage[caption=false,font=normalsize,labelfont=sf,textfont=sf]{subfig}
\usepackage{textcomp}
\usepackage{stfloats}
\usepackage{url}
\usepackage{verbatim}
\usepackage{graphicx}
\usepackage{cite}
\usepackage{booktabs}
\usepackage{multirow}
\theoremstyle{plain}
\newtheorem{thm}{Theorem}
\newtheorem{assumption}[thm]{Assumption}
\newtheorem{prop}[thm]{Proposition}
\newtheorem{cor}[thm]{Corollary}
\newtheorem{lem}[thm]{Lemma}
\theoremstyle{definition}

\theoremstyle{remark}
\newtheorem{rem}[thm]{Remark}

\begin{document}

\title{Nonconvex Singular-Value Shrinkage for Low-Rank Image Denoising: Global Linear Convergence and Oracle Error Bounds}

\author{
Wenbin Wang,
Jun Zhang$^{\dagger}$,
Yixin Yan$^{\dagger}$,
Zepeng Zhang$^{\dagger}$,
Peng Qiu$^{\dagger}$,
Hanqi Feng,
Qiaochu Xing,
Yuan Gao,
Xin Jin,
Barnabas Poczos,
Li Erran Li,
and Wenjun Zeng
\thanks{$^{\dagger}$Equal contribution.}
\thanks{Wenbin Wang, Jun Zhang and Yixin Yan and Zepeng Zhang are with the School of Information Science and Technology, ShanghaiTech University, Shanghai, China.} 
\thanks{Zepeng Zhang is with the Institute of Electrical Engineering, \'Ecole Polytechnique F\'ed\'erale de Lausanne (EPFL), Lausanne, Switzerland.}
\thanks{Peng Qiu, Hanqi Feng are with the Machine Learning Department, Carnegie Mellon University, Pittsburgh, USA.}
\thanks{Qiaochu Xing is with the Mathematical Institute, University of Oxford, Oxford, UK.}
\thanks{Yuan Gao, Xin Jin and Wenjun Zeng are with the OmniVision-IDT Joint Laboratory for Intelligent Image Sensing, Ningbo, China.}
\thanks{Li Erran Li is with the Computer Science Department, Columbia University, New York, USA.}
}

\markboth{IEEE Transactions on Signal Processing,~Vol.~XX, No.~X, XXXX~2026}%
{Author \MakeLowercase{\textit{et al.}}: Nonconvex Singular-Value Shrinkage for Low-Rank Image Denoising}

\maketitle

\begin{abstract}
Singular value shrinkage with adaptive weights underlies many low-rank image denoising methods.
Existing analyses of these methods establish monotone descent or convergence to stationary points, but no convergence rate.
In this paper, we analyze adaptive weighted nuclear norm minimization (AWNNM) with folded-concave penalties.
Its majorization--minimization (MM) iteration reweights and thresholds the singular values of the observation matrix $\boldsymbol{Y}\in\mathbb{R}^{m\times n}$ in closed form.
The analysis hinges on the maximum concavity $L_p$ of the penalty, i.e., the Lipschitz constant of the penalty derivative.
We prove that, for $L_p<1$, the iteration map is a Frobenius-norm contraction with dimension-free modulus $L_p$, so AWNNM converges linearly to a unique fixed point from any initialization.
Although the penalty is nonconvex, the objective is $(1-L_p)$-strongly convex.
The fixed point is thus its unique global minimizer, and the objective values converge linearly with rate $L_p^2$.
Under a minimum signal strength condition, the fixed point coincides with the oracle estimator, i.e., the truncated singular value decomposition (SVD) of $\boldsymbol{Y}$ at the true rank $r$.
Its Frobenius-norm error is $O(\sigma\sqrt{r(m+n)})$ with high probability for independent and identically distributed (i.i.d.) sub-Gaussian noise with variance proxy $\sigma^2$.
A deterministic bias--noise decomposition further gives a spectrum- and rank-dependent sufficient condition under which the folded-concave error bound is smaller than those of nuclear norm minimization (NNM) and weighted NNM (WNNM).
Synthetic experiments confirm the predicted rates and the loss of uniqueness at $L_p=1$, and experiments on structured images delineate the signal-strength and noise-model regimes where folded-concave shrinkage leads or trails NNM and WNNM.
\end{abstract}

\begin{IEEEkeywords}
Low-rank matrix estimation, nonconvex regularization, weighted nuclear norm, folded-concave penalty, singular value thresholding, majorization--minimization, contraction mapping, hyperspectral image denoising, video denoising.
\end{IEEEkeywords}

\input{sec/1_Intro}
\input{sec/2_Preliminaries}
\input{sec/3_Theory}
\input{sec/4_Method}
\input{sec/5_Experiments}
\input{sec/6_Conclusion}

\bibliographystyle{IEEEtran}
\bibliography{ref}

\vfill

\end{document}

%% file: sec/1_Intro.tex
\section{Introduction}
\label{sec:intro}

\begin{figure*}[!t]
\centering
\includegraphics[width=\textwidth]{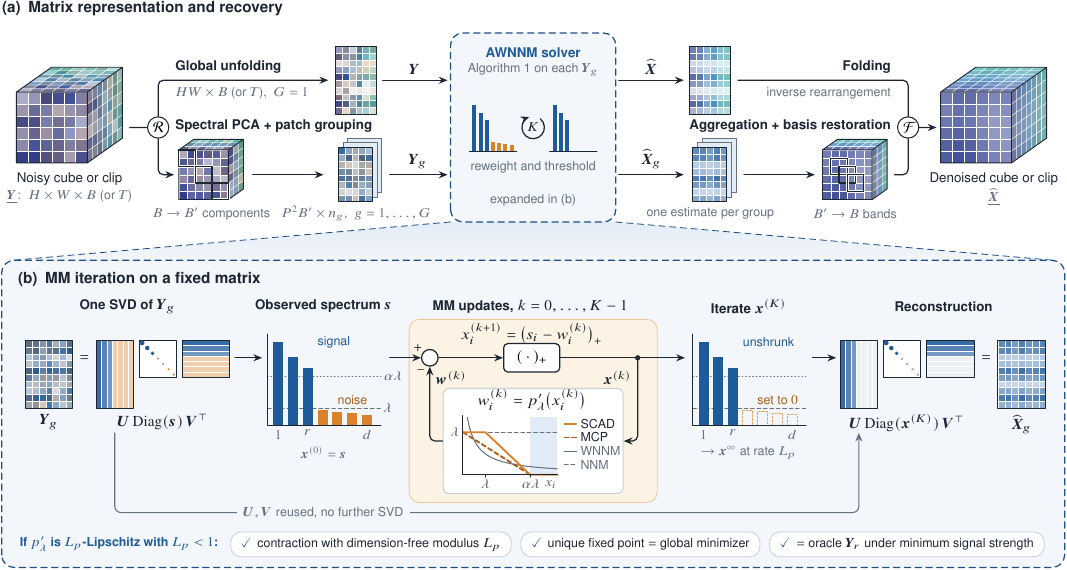}
\caption{Overview of the denoising procedure.
(a)~Matrix representation and recovery.
A noisy hyperspectral cube or video clip is mapped by $\mathcal{R}$ either to a single global unfolding ($G=1$) or, for hyperspectral data, to nonlocal patch groups $\boldsymbol{Y}_g\in\mathbb{R}^{P^2B'\times n_g}$ formed after projection onto $B'$ spectral principal components.
The estimates are mapped back by $\mathcal{F}$, that is, by folding, or by patch aggregation followed by restoration of the spectral basis.
(b)~MM iteration on a fixed matrix. A single SVD of $\boldsymbol{Y}_g$ gives the observed spectrum $\boldsymbol{s}$ and the singular vectors $\boldsymbol{U}$ and $\boldsymbol{V}$. Starting from $\boldsymbol{x}^{(0)}=\boldsymbol{s}$, each update recomputes the weights $w_i=p'_{\lambda}(x_i)$ from the current iterate and thresholds the same spectrum $\boldsymbol{s}$.
The inset compares the weight functions of the shrinkage rules, of which only the SCAD and MCP weights vanish beyond a level $\alpha\lambda$.
After $K$ updates, the estimate is reconstructed as $\boldsymbol{U}\operatorname{Diag}(\boldsymbol{x}^{(K)})\boldsymbol{V}^{\top}$.
Blue and orange mark the $r$ leading and the remaining components, and the spectrum is drawn under the minimum signal strength condition, where the leading singular values exceed $\alpha\lambda$ and stay unshrunk and the remaining ones lie below $\lambda$ and are set to zero.
The deterministic guarantees apply within the dashed boundary when $L_p<1$, whereas the data-dependent grouping and aggregation lie outside it.
All glyphs are schematic.}
\label{fig:workflow}
\end{figure*}

\IEEEPARstart{S}{ingular} value shrinkage is a core step of many low-rank image denoisers~\cite{zhang2014hyperspectral,5539849,maggioni2013nonlocal,xu2015patch,he2015total,wen2017sparsity,chen2019low,yang2022nonconvex}.
It works because the signal and the noise occupy the singular value spectrum differently.
Image data are highly redundant, since adjacent spectral bands and successive video frames are strongly correlated and similar patches recur across an image.
Arranging such data as a matrix therefore concentrates the signal energy in a few leading singular values, so the signal matrix is approximately low-rank~\cite{zhuang2021glf,guo2016videolr,xia2017mrwnnm}.
The two common arrangements are the global unfolding~\cite{kolda2009tensor,candes2011robust}, whose columns are vectorized spectral bands or video frames, and the nonlocal patch group~\cite{dabov2007image,gu2014weighted}, whose columns are vectorized patches from anywhere in the image that resemble a shared reference patch (Fig.~\ref{fig:workflow}(a)).
The observation matrix built this way also contains noise, which is independent across entries and thus lacks such correlation.
The noise energy therefore spreads almost evenly over all singular values, and for an $m\times n$ matrix every noise singular value stays below about $\sqrt{m}+\sqrt{n}$ times the noise standard deviation~\cite{vershynin2012introduction,vershynin2018high}.

When the signal singular values clearly exceed the largest noise singular value, the leading part of the observed spectrum is dominated by the signal and the remaining part by the noise.
Shrinking the smaller singular values then removes the noise outside a few leading directions.
Because the noise is spread evenly, the directions that are kept contain almost all of the signal but only a small fraction of the noise.
This separation is a property of the observation matrix itself, so singular value shrinkage needs no clean training data.
This matters for two reasons.
Acquisition constraints keep the signal-to-noise ratio low~\cite{li2007resolution,pournaghi2014coded,jia2022tradeoffs}, so clean references are hard to capture.
Spectral sensors also differ in band configuration.
A learned denoiser is most accurate when the test distribution matches its training data~\cite{zhang2018ffdnet,tian2020deep,zhang2022drunet,liang2021swinir,zamir2022restormer}, so it may not transfer from one sensor to another.
Other model-based priors are expressed through sparse codes in a dictionary~\cite{elad_et_al_2006,dabov2007image,zoran2011learning} or through a pretrained denoiser in a plug-and-play scheme~\cite{romano_et_al_2016,renaud2024plug}, whereas singular value shrinkage acts directly on the spectrum of the observation matrix.

The simplest way to exploit the separation between the signal and noise singular values is to keep only the leading components and discard the rest~\cite{eckart1936approximation}, as in denoising by principal component analysis (PCA)~\cite{pearson1901lines,zhang2010two}.
This hard truncation needs the true rank of the signal, which is unavailable in practice.
Keeping the singular values above a threshold avoids the need to know the rank~\cite{gavish2014optimal} but makes the estimate discontinuous, since a small perturbation of the data can add or remove a whole component~\cite{fan2001variable,breiman1996heuristics}.
Shrinkage rules remove this discontinuity by subtracting a threshold from each singular value and clipping the result at zero.
Rules of this kind differ only in their thresholds, which are also called weights.
Nuclear norm minimization (NNM) replaces the rank with its convex surrogate, the nuclear norm~\cite{fazel2001rank,cai2010singular,candes2010power,candes2011robust}.
Because the nuclear norm is the sum of the singular values, NNM applies the same threshold $\lambda$ to every singular value.
This uniform threshold also shrinks the leading components that carry most of the signal and thus biases the estimate.

Weighted nuclear norm minimization (WNNM) reduces this bias by assigning component-dependent thresholds $w_i$, typically smaller ones to larger singular values~\cite{gu2014weighted,zha2019rank}.
Its original weights are inversely proportional to the singular values of a reference estimate, and WNNM refers to this choice throughout the paper.
These weights stay positive for every finite singular value, so WNNM still shrinks the leading components and reduces their bias without removing it.
Removing it requires weights that vanish for sufficiently large singular values~\cite{nie2012robust,hu2012fast}.
Folded-concave penalties achieve this with adaptive weights.
Two standard examples are the smoothly clipped absolute deviation (SCAD) penalty~\cite{fan2001variable} and the minimax concave penalty (MCP)~\cite{zhang2010nearly}.
Each weight is the derivative $p'_{\lambda}(\sigma_i)$ of the penalty $p_{\lambda}$ at the current singular value $\sigma_i$.
This derivative is nonincreasing, equal to the NNM threshold $\lambda$ at the origin and identically zero beyond a penalty-dependent level.
However, smaller weights also suppress less noise.
The net effect of adaptive weighting therefore depends on whether the bias it removes from the leading components exceeds the additional noise it retains in the tail of the spectrum.

Assessing this trade-off requires characterizing the estimator that each rule defines.
For NNM and WNNM, the weights are independent of the estimate, and hence the estimator is an explicit function of the observation.
Their errors can therefore be analyzed directly through the observed singular values~\cite{candes2013sure,donoho2014minimax}.
In contrast, folded-concave weights depend on the singular values of the estimate itself, and hence the estimator is defined only implicitly and computed iteratively in practice.
Each iteration recomputes the weights from the current estimate.
It then applies a weighted singular value thresholding (weighted-SVT) map, which keeps the singular vectors of the observation and thresholds each of its singular values with the corresponding weight.
Each update is thus available in closed form, like the spectral updates of generalized singular value thresholding~\cite{lu2015generalized}.
Repeating this update gives an iteratively reweighted nuclear norm scheme, which is a majorization--minimization (MM) method for the underlying nonconvex spectral objective~\cite{hunter2004tutorial,lu2014generalized,7362209,sun2016majorization}.
The available analyses show that the objective decreases monotonically or that the iterates approach stationary points~\cite{lu2014generalized,7362209,zhang2010analysis}.
They give no convergence rate.
Because the penalty is nonconvex, they also cannot rule out multiple stationary points or identify the one that the iteration reaches.
Identifying this point is therefore a prerequisite for both bounding the estimation error and resolving this trade-off.

In this paper, we identify this point and the rate at which the iteration reaches it.
To this end, we cast the iteration as the MM algorithm of adaptive weighted nuclear norm minimization (AWNNM), which fits the observation matrix $\boldsymbol{Y}\in\mathbb{R}^{m\times n}$ by least squares under a folded-concave spectral penalty.
Because the penalty is concave, its linearization at the current singular values majorizes it, and the minimizer of the resulting weighted nuclear norm surrogate is the weighted-SVT update above.
Fig.~\ref{fig:workflow}(b) depicts this iteration.
The maximum concavity $L_p$ of $p_{\lambda}$~\cite{zhang2010nearly} equals the Lipschitz constant of $p'_{\lambda}$ and governs the convergence of this iteration.
We prove that if $L_p<1$, the iteration map is a contraction in the Frobenius norm with a dimension-free modulus $L_p$.
The iterates then converge to a unique fixed point at the linear rate $L_p$ from any starting point~\cite{granas2003fixed}.
When $L_p<1$, the AWNNM objective is also $(1-L_p)$-strongly convex, although its penalty is nonconvex.
Consequently, the fixed point is the unique global minimizer of this objective, and the optimality gap decays linearly with rate $L_p^2$.

We next quantify how accurately this fixed point estimates the signal.
The fixed point keeps the singular vectors of $\boldsymbol{Y}$, and each of its singular values is obtained from the corresponding singular value of $\boldsymbol{Y}$ by a scalar thresholding rule determined by $p_{\lambda}$.
Its accuracy therefore depends on where the singular values of $\boldsymbol{Y}$ fall relative to the threshold.
We characterize this through a minimum signal strength condition, the matrix analogue of the condition used for folded-concave penalties in sparse estimation~\cite{zhang2010nearly,fan2014strong,gui2016towards}.
The condition places the leading singular values of $\boldsymbol{Y}$ beyond the level at which the penalty derivative vanishes and the remaining ones below the threshold.
The thresholding rule then leaves the leading components unshrunk and removes the rest.
The fixed point therefore equals the truncated SVD $\boldsymbol{Y}_r$ of $\boldsymbol{Y}$ at the signal rank $r$, which is known as the oracle estimator because computing it requires knowing $r$.
Whenever the condition holds, AWNNM attains the oracle estimator without knowing $r$.
The error of this estimator comes from the noise that lies in its $r$ leading components.
If the noise entries are independent and identically distributed (i.i.d.) sub-Gaussian with variance proxy $\sigma^2$, this error is $O(\sigma\sqrt{r(m+n)})$ in the Frobenius norm with high probability.
When the condition fails, the fixed point may still shrink the leading components, and we bound this residual shrinkage explicitly.

To compare the shrinkage rules, we derive a deterministic error bound that applies to all of them on the same observation matrix.
Apart from a perturbation term shared by every rule, this bound consists of a bias term and a tail term.
The bias term measures how much the $r$ leading singular values of $\boldsymbol{Y}$ are shrunk, and the tail term measures how much of the remaining singular values survives thresholding.
Larger tail thresholds therefore give a smaller tail term.
NNM applies the threshold $\lambda$ to every singular value, so its bias term equals $\sqrt{r}\lambda$.
WNNM computes its weights from a reference estimate, and its positive leading weights keep the bias term above zero.
When the same reference estimate separates the leading components from the tail, folded-concave weights vanish on the leading components and are at least $\lambda/2$ on the tail.
Their bias term is therefore zero, but their tail thresholds may fall below $\lambda$.
The folded-concave bound is smaller than the NNM bound whenever its tail term exceeds that of NNM by less than $\sqrt{r}\lambda$.
It is smaller than the WNNM bound whenever its tail term is less than the sum of the WNNM bias and tail terms.

We test these results on synthetic data and real-world data.
Synthetic experiments reproduce both predicted rates and show that uniqueness fails at the boundary of the contraction condition.
We next use nonlocal hyperspectral patch groups, which typically satisfy the minimum signal strength condition.
On these groups, SCAD and MCP lead both NNM and WNNM in all nine scene--noise combinations, with margins over NNM that grow with the noise level.
To probe the scope of the analysis, we also use the global unfolding, whose slowly decaying spectrum violates this condition.
SCAD and MCP still improve on NNM in every combination there.
The unseparated tail retains substantial noise energy, which favors the larger tail weights of WNNM.
WNNM thus leads the shrinkage rules in seven of the nine combinations, consistent with the bias--noise trade-off.
Under non-i.i.d.\ noise, NNM is preferable for fully aligned coherent contamination and on average for signal-dependent real sensor noise.
Finally, we compare AWNNM with a publicly released noise-blind learned denoiser trained on 31-band data.
MCP leads on the 200- and 204-band cubes, whose band counts differ most from the training data.
The learned denoiser leads on the 103-band cube and on native 31-band data above the lowest noise levels.

\textbf{Contributions.}
The main contributions of this paper are summarized as follows.
\begin{itemize}
\item We establish a convergence theory for the AWNNM iteration.
Whenever the maximum concavity of the penalty is below one, we prove that the iteration reaches a unique fixed point linearly from every starting point at a dimension-free rate.
This condition holds for SCAD and MCP throughout their admissible ranges and is tight.
\item We show that a maximum concavity below one makes the AWNNM objective strongly convex despite the nonconvexity of its penalty.
The fixed point is therefore the only global minimizer, and the objective decreases linearly toward its minimum.
Consecutive iterates further provide a computable certificate for stopping the iteration.
\item We relate the fixed point to estimation accuracy.
Under a minimum signal strength condition, we prove that it coincides with the oracle estimator and attains the oracle Frobenius-norm rate $O(\sigma\sqrt{r(m+n)})$ with high probability.
Without this condition, we explicitly bound the residual shrinkage of the leading components.
\item We develop a deterministic bias--noise analysis that covers the three shrinkage rules on a common observation matrix.
It identifies when the folded-concave bound falls below both the NNM bound and the WNNM bound in terms of the observed singular values and the rank.
\item Our theoretical findings are corroborated by experiments on synthetic matrices as well as hyperspectral and video data.
These experiments also delineate the conditions under which adaptive weighting is advantageous.
\end{itemize}

The remainder of the paper is organized as follows.
Section~\ref{sec:formulation} formulates the AWNNM estimator and derives its MM iteration.
Section~\ref{sec:convergence} establishes the convergence and estimation guarantees and compares the error bounds of the shrinkage rules.
Section~\ref{sec:denoising} maps hyperspectral and video data to observation matrices, and Section~\ref{sec:experiments} reports the experiments.
Section~\ref{sec:conclusion} concludes the paper and discusses future directions.

\textit{Notation.}
Boldface uppercase letters denote matrices, and boldface lowercase letters denote vectors.
Three-way data arrays are denoted by underlined boldface letters such as $\underline{\boldsymbol{Y}}$.
Calligraphic letters denote operators and sets.
For $\boldsymbol{A}\in\mathbb{R}^{m\times n}$, $\boldsymbol{A}^{\top}$ is its transpose and $\mathrm{rank}(\boldsymbol{A})$ is its rank.
Its singular values are ordered as $\sigma_1(\boldsymbol{A})\geq\cdots\geq\sigma_d(\boldsymbol{A})$ with $d=\min\{m,n\}$ and collected in $\sigma(\boldsymbol{A})=(\sigma_1(\boldsymbol{A}),\ldots,\sigma_d(\boldsymbol{A}))$.
The Frobenius norm is $\|\boldsymbol{A}\|_{\mathrm F}$, and $\|\cdot\|_2$ denotes the Euclidean norm of a vector or the spectral norm of a matrix.
For matrices of the same size, $\langle\boldsymbol{A},\boldsymbol{B}\rangle=\mathrm{tr}(\boldsymbol{A}^{\top}\boldsymbol{B})$ is the trace inner product.
We write $\operatorname{Diag}(\boldsymbol{v})$ for the diagonal matrix with diagonal $\boldsymbol{v}$ and $\operatorname{vec}(\cdot)$ for the vectorization of an array.
The positive part $(t)_+=\max\{t,0\}$ is applied entrywise to vectors.
A hat marks an estimate, and the superscript $(k)$ indexes the $k$-th iterate.
The unsubscripted $\sigma$ denotes the noise level, and $O(\cdot)$ hides constant factors.

%% file: sec/2_Preliminaries.tex
\section{Adaptive Spectral Shrinkage and MM Algorithm}
\label{sec:formulation}

In this section, we first introduce the observation model and review NNM and WNNM within a unified weighted singular value thresholding framework.
Building on this framework, we formulate the AWNNM estimator for a class of folded-concave penalties and derive its MM algorithm.

\subsection{Structured Low-Rank Observation Model}

We consider
\begin{equation}
\boldsymbol{Y}=\boldsymbol{X}^{*}+\boldsymbol{E}, \qquad \mathrm{rank}(\boldsymbol{X}^{*})=r,
\label{eq:observation-model}
\end{equation}
where $\boldsymbol{X}^{*}$ is the unknown low-rank signal and $\boldsymbol{E}$ is additive noise.
Let $\varepsilon\geq\|\boldsymbol{E}\|_2$ be a bound on the spectral norm of the noise.
The observation matrix $\boldsymbol{Y}\in\mathbb{R}^{m\times n}$ collects vectorized spectral bands or video frames in a global unfolding, or vectorized patches in a nonlocal patch group.

\subsection{Weighted Singular Value Thresholding}

For the fully observed denoising model, a direct rank-penalized estimator is
\begin{align}
\min_{\boldsymbol{X}} \frac{1}{2}\|\boldsymbol{Y} - \boldsymbol{X}\|_\mathrm{F}^2 + \lambda \,\mathrm{rank}\left(\boldsymbol{X}\right), \label{eq:rank-minimization}
\end{align}
where $\lambda>0$ is the regularization parameter.
Problem \eqref{eq:rank-minimization} has a hard singular-value-thresholding solution~\cite{candes2013sure}, but the rank penalty is nonconvex, and its estimator is discontinuous at the threshold.
NNM replaces the rank with its convex surrogate, the nuclear norm, which is the sum of the singular values~\cite{fazel2001rank,cai2010singular}.
Its solution is singular value soft thresholding~\cite{cai2010singular}, which shrinks every retained component by the same amount $\lambda$.
When the matrix is approximately low-rank, this uniform threshold also biases the leading components, which carry most of the signal.
WNNM~\cite{gu2014weighted} reduces this bias by assigning component-dependent weights,
\begin{equation}
\min_{\boldsymbol{X}} \frac{1}{2}\|\boldsymbol{Y}-\boldsymbol{X}\|_\mathrm{F}^2 + \sum_{i=1}^d w_i\sigma_i(\boldsymbol{X}),
\label{eq:weighted-nn}
\end{equation}
where $w_i\geq0$ is the weight of the $i$-th largest singular value and acts as its threshold.
Smaller weights on the leading components shrink them less~\cite{zha2019rank}.
For ordered weights, problem \eqref{eq:weighted-nn} admits a closed-form solution.

\begin{lem}[Theorem 2.3 in \cite{chen2013reduced}]\label{lem:wsvt}
For $0\leq w_1\leq\cdots\leq w_d$, a global solution of \eqref{eq:weighted-nn} is
$\widehat{\boldsymbol{X}}=\mathcal{T}_{\boldsymbol{w}}(\boldsymbol{Y})$, where
\begin{align}
\mathcal{T}_{\boldsymbol{w}}(\boldsymbol{Y})
=\boldsymbol{U}\operatorname{Diag}
\bigl\{(\sigma_i(\boldsymbol{Y})-w_i)_+\bigr\}_{i=1}^{d}
\boldsymbol{V}^{\top},
\label{eq:closed-form}
\end{align}
and the columns of $\boldsymbol{U}\in\mathbb{R}^{m\times d}$ and $\boldsymbol{V}\in\mathbb{R}^{n\times d}$ are the left and right singular vectors of $\boldsymbol{Y}$ associated with $\sigma_1(\boldsymbol{Y})\geq\cdots\geq\sigma_d(\boldsymbol{Y})$.
\end{lem}

We call $\mathcal{T}_{\boldsymbol{w}}$ the weighted singular value thresholding (weighted-SVT) map.
With $w_i=\lambda$ for all $i$, it reduces to the soft thresholding of NNM.
The original WNNM sets its weights inversely proportional to the singular values of a reference estimate~\cite{gu2014weighted}, and we use this rule throughout,
\[
w_i^{\mathrm W}=\frac{\rho_{\mathrm W}}{\widetilde{s}_i+\eta_{\mathrm W}},
\qquad \widetilde{s}_1\geq\cdots\geq\widetilde{s}_d\geq0,
\]
where $\widetilde{s}_i$ are the singular values of the reference estimate and $\rho_{\mathrm W}>0$ is a weight scale.
A small constant $\eta_{\mathrm W}>0$ keeps the ratio finite when a singular value vanishes.
Because $\widetilde{s}_i$ is nonincreasing, these weights are nondecreasing in $i$, so Lemma~\ref{lem:wsvt} applies.

\subsection{Folded-Concave Penalties and the AWNNM Estimator}

In NNM and WNNM, the weights do not depend on the estimate and remain positive, so every retained singular value is shrunk and the reconstruction keeps a shrinkage bias on the signal subspace~\cite{7362209}.
Removing that bias requires weights that vanish on sufficiently large singular values.
A folded-concave penalty provides such weights through its derivative, which vanishes beyond a finite multiple of $\lambda$~\cite{fan2001variable}.

We therefore apply such a penalty $p_{\lambda}$ to each singular value, giving
\begin{align}
\underset{\boldsymbol{X}}{\min} \quad
F_{\lambda}(\boldsymbol{X};\boldsymbol{Y})
\triangleq \frac{1}{2}\left\|\boldsymbol{X}-\boldsymbol{Y}\right\|_{\mathrm{F}}^{2}
+\sum_{i=1}^{d} p_{\lambda}\left(\sigma_{i}(\boldsymbol{X})\right)
\label{eq:nonconvex-objective}
\end{align}
where $\lambda>0$ is the regularization parameter.
For a fixed observation, we write $F_{\lambda}$ for $F_{\lambda}(\cdot\,;\boldsymbol{Y})$.
For $t\geq0$, $\partial^{+}p_{\lambda}(t)$ denotes the superdifferential of $p_{\lambda}$ at $t$, and $p'_{\lambda}(t)$ denotes any element of it, which equals the derivative wherever $p_{\lambda}$ is differentiable.
We consider the class of penalties that satisfy the following assumption and state all results for this class.

\begin{assumption} \label{assu:penalty}
The penalty $p_{\lambda}:[0,\infty)\rightarrow[0,\infty)$ satisfies:
    \begin{itemize}
        \item $p_{\lambda}$ is concave and nondecreasing on $[0,\infty)$, with $p_{\lambda}(0)=0$, and is differentiable almost everywhere on $(0,\infty)$. 
        \item For $t_1\geq t_2\geq0$, $0\leq p^{\prime}_{\lambda}(t_1)\leq p^{\prime}_{\lambda}(t_2)\leq\lambda$, and $\lim_{t\rightarrow0}p^{\prime}_{\lambda}(t)=\lambda$.
        \item There exists $\alpha>0$ such that $p_{\lambda}^{\prime}(t)=0$ for all $t\geq\alpha\lambda$.
        \item There exists $c\in(0,\alpha)$ such that $p_{\lambda}^{\prime}(c\lambda)\geq\lambda/2$.
    \end{itemize}
\end{assumption}
 
The first two conditions make $p_{\lambda}$ act as a threshold at level $\lambda$ near the origin.
The third makes the penalty constant beyond $\alpha\lambda$, so components above this level are left unshrunk.
The fourth guarantees that a component below $c\lambda$ is still thresholded at level at least $\lambda/2$.

We give two representative members of this class: the smoothly clipped absolute deviation (SCAD) penalty~\cite{fan2001variable} and the minimax concave penalty (MCP)~\cite{zhang2010nearly}.
SCAD is given by
\[
p_{\lambda}(t)=
\begin{cases}
\lambda t, & 0\leq t\leq\lambda,\\
\dfrac{-t^2+2a\lambda t-\lambda^2}{2(a-1)}, & \lambda<t\leq a\lambda,\\
\dfrac{\lambda^2(a+1)}{2}, & t>a\lambda,
\end{cases}
\]
with concavity parameter $a>2$ and the standard choice $a=3.7$~\cite{fan2001variable}.  
MCP is given by
\[
p_{\lambda}(t)=\lambda\int_{0}^{t}\left(1-\frac{z}{\lambda a}\right)_{+}\mathrm{d}z,
\qquad t\geq0,
\]
with concavity parameter $a>1$. 
SCAD satisfies Assumption~\ref{assu:penalty} with $\alpha=a$ and, for instance, $c=1$.
MCP satisfies it with $\alpha=a$ and any $c\leq a/2$.
The supplementary material records the corresponding supergradients.

\subsection{MM Algorithm and the Weighted-SVT Update}
\label{sec:mm}

The majorization--minimization (MM) algorithm~\cite{hunter2004tutorial,sun2016majorization} minimizes $F_{\lambda}$ through a sequence of surrogate problems.
At the current point $\boldsymbol{Z}$, the surrogate function $\overline{F}(\cdot\mid\boldsymbol{Z})$ majorizes $F_{\lambda}$, that is, $\overline{F}(\boldsymbol{X}\mid\boldsymbol{Z})\geq F_{\lambda}(\boldsymbol{X})$ for all $\boldsymbol{X}$ with equality at $\boldsymbol{X}=\boldsymbol{Z}$.
The next iterate is a minimizer of $\overline{F}(\cdot\mid\boldsymbol{Z})$.
These two properties guarantee monotone descent of $F_{\lambda}$ along the iterates.

Since $p_{\lambda}$ is concave, for any $t,t_0\geq0$ and any $\xi\in\partial^{+}p_{\lambda}(t_0)$,
\begin{equation}
p_{\lambda}(t)\leq p_{\lambda}(t_0)+\xi(t-t_0).
\label{eq:penalty-majorization}
\end{equation}
Applying \eqref{eq:penalty-majorization} to each singular value at $\widehat{\boldsymbol{X}}^{(k-1)}$ and adding the least-squares term gives the surrogate
\begin{equation}
\begin{split}
\overline{F}\bigl(\boldsymbol{X}\mid\widehat{\boldsymbol{X}}^{(k-1)}\bigr)
&=\tfrac{1}{2}\|\boldsymbol{X}-\boldsymbol{Y}\|_{\mathrm{F}}^{2}
+\sum_{i=1}^{d}p_{\lambda}\bigl(\sigma_i^{(k-1)}\bigr)\\
&\quad\quad+\sum_{i=1}^{d}w_i^{(k-1)}
\bigl(\sigma_i(\boldsymbol{X})-\sigma_i^{(k-1)}\bigr),
\end{split}
\label{eq:full-mm-surrogate}
\end{equation}
where $\sigma_i^{(k-1)}=\sigma_i(\widehat{\boldsymbol{X}}^{(k-1)})$ and $w_i^{(k-1)}\in\partial^{+}p_{\lambda}(\sigma_i^{(k-1)})$. 
Dropping the terms independent of $\boldsymbol{X}$ leaves the weighted nuclear norm subproblem
\begin{align}
\widehat{\boldsymbol{X}}^{(k)}\in\arg\min_{\boldsymbol{X}}\;\tfrac{1}{2}\|\boldsymbol{X}-\boldsymbol{Y}\|_{\mathrm{F}}^{2}+\sum_{i=1}^{d}w_i^{(k-1)}\sigma_i(\boldsymbol{X}).
\label{eq:local-linear-approx}
\end{align}
Each iteration therefore solves a weighted nuclear norm problem whose weights adapt to the current iterate, and we accordingly call \eqref{eq:nonconvex-objective} the adaptive weighted nuclear norm minimization (AWNNM) estimator.

Subproblem \eqref{eq:local-linear-approx} is an instance of \eqref{eq:weighted-nn} with $w_i=w_i^{(k-1)}$.
Since the singular values of every iterate are ordered and $p'_{\lambda}$ is nonincreasing, these weights satisfy $0\leq w_1^{(k-1)}\leq\cdots\leq w_d^{(k-1)}$.
Lemma~\ref{lem:wsvt} then solves the subproblem in closed form, and each MM iteration takes the explicit form
\begin{equation}
\widehat{\boldsymbol{X}}^{(k)}=\mathcal{G}\bigl(\widehat{\boldsymbol{X}}^{(k-1)}\bigr),
\qquad
\mathcal{G}(\boldsymbol{X})\coloneqq\mathcal{T}_{\boldsymbol{w}(\boldsymbol{X})}(\boldsymbol{Y}),
\label{eq:mm-iteration}
\end{equation}
where $\boldsymbol{w}(\boldsymbol{X})_i=p'_{\lambda}(\sigma_i(\boldsymbol{X}))$.
The singular vectors of $\boldsymbol{Y}$ are the same at every iteration, so the SVD is computed once and each subsequent step only recomputes $d$ weights and applies the weighted-SVT map.  
Algorithm~\ref{alg:MM} states the resulting procedure.

\begin{algorithm}[t]
\caption{MM algorithm for AWNNM}
\label{alg:MM}
\KwIn{Observation $\boldsymbol{Y}$, penalty $p_{\lambda}$, budget $K$}
\KwOut{Estimate $\widehat{\boldsymbol{X}}^{(K)}$}
Compute the SVD of $\boldsymbol{Y}$\;
$\widehat{\boldsymbol{X}}^{(0)}\leftarrow\boldsymbol{Y}$\;
\For{$k=1,\ldots,K$}{
    $w_i^{(k-1)}\in\partial^{+}p_{\lambda}
    \bigl(\sigma_i(\widehat{\boldsymbol{X}}^{(k-1)})\bigr)$,
    $i=1,\ldots,d$\;
    $\widehat{\boldsymbol{X}}^{(k)}\leftarrow
    \mathcal{T}_{\boldsymbol{w}^{(k-1)}}(\boldsymbol{Y})$
    by \eqref{eq:closed-form}\;
}
\end{algorithm}

%% file: sec/3_Theory.tex
\section{Convergence and Statistical Guarantees}
\label{sec:convergence}

In this section, we establish when the AWNNM iteration converges and how accurately its fixed point estimates the signal.
We first prove that the iteration converges linearly to the unique global minimizer of $F_{\lambda}$ if the maximum concavity satisfies $L_p<1$.
Using the bound $\varepsilon$ on the noise in~\eqref{eq:observation-model}, we then show that this minimizer is the oracle estimator under a minimum signal strength condition.
Finally, we compare the errors of NNM, WNNM, and folded-concave weights through a bias--noise decomposition.

\subsection{Global Convergence and Maximum Concavity}
\label{sec:curvature-axis}

The NNM, WNNM, and folded-concave weights all take the form $w_i=\varphi(\sigma_i(\boldsymbol{X}))$ for a scalar weight function $\varphi$.  
NNM takes $\varphi\equiv\lambda$, WNNM takes $\varphi(t)=\rho_{\mathrm W}/(t+\eta_{\mathrm W})$, and a folded-concave penalty takes $\varphi=p'_{\lambda}$. 
We therefore analyze the three shrinkage rules through the single induced map
\[
\mathcal{G}_{\varphi}(\boldsymbol{X})=\mathcal{T}_{\varphi(\sigma(\boldsymbol{X}))}(\boldsymbol{Y}),
\]
where $\varphi$ acts entrywise.
Each of the three weight functions is nonincreasing, so the induced weights are nondecreasing along the ordered spectrum.
Lemma~\ref{lem:wsvt} therefore applies at every argument, and $\mathcal{G}_{\varphi}$ is an exact weighted-SVT update.  
We show next that the Lipschitz constant of $\varphi$ alone decides whether $\mathcal{G}_{\varphi}$ contracts and with what modulus.
For $\varphi=p'_{\lambda}$, this constant is the maximum concavity of the penalty~\cite{zhang2010nearly}.

\begin{prop}[Lipschitz constant and contraction of $\mathcal{G}_{\varphi}$]
\label{prop:curvature-axis}
Let $\varphi:[0,\infty)\to[0,\infty)$ be Lipschitz with constant
\[
L\coloneqq\sup_{t\neq t'}\frac{|\varphi(t)-\varphi(t')|}{|t-t'|}.
\]
Then the following hold.
\begin{enumerate}
\item[(i)] For all $\boldsymbol{X},\boldsymbol{X}'\in\mathbb{R}^{m\times n}$,
\[
\|\mathcal{G}_{\varphi}(\boldsymbol{X})-\mathcal{G}_{\varphi}(\boldsymbol{X}')\|_{\mathrm F}
\leq L\,\|\boldsymbol{X}-\boldsymbol{X}'\|_{\mathrm F}.
\]
\item[(ii)] If $L<1$, then $\mathcal{G}_{\varphi}$ has a unique fixed point $\widehat{\boldsymbol{X}}^{\infty}$, which is diagonal in the singular basis of $\boldsymbol{Y}$, and the iterates converge to it linearly with rate $L$ from any initialization.
\end{enumerate}
\end{prop}

\begin{proof}
Fix a reduced SVD $\boldsymbol{Y}=\boldsymbol{U}\operatorname{Diag}(\boldsymbol{s})\boldsymbol{V}^{\top}$ as in Lemma~\ref{lem:wsvt}, with $\boldsymbol{s}=\sigma(\boldsymbol{Y})$ and $s_i=\sigma_i(\boldsymbol{Y})$.
\begin{itemize}
    \item For (i), write $\boldsymbol{w}=\varphi(\sigma(\boldsymbol{X}))$ and $\boldsymbol{w}'=\varphi(\sigma(\boldsymbol{X}'))$, with $\varphi$ applied entrywise. 
    Then $\mathcal{G}_{\varphi}(\boldsymbol{X})=\boldsymbol{U}\operatorname{Diag}\{(s_i-w_i)_+\}\boldsymbol{V}^{\top}$, and since $\boldsymbol{U}$ and $\boldsymbol{V}$ have orthonormal columns,
    \begin{align*}
    &\|\mathcal{G}_{\varphi}(\boldsymbol{X})-\mathcal{G}_{\varphi}(\boldsymbol{X}')\|_{\mathrm F} \\
    =&\|(\boldsymbol{s}-\boldsymbol{w})_+-(\boldsymbol{s}-\boldsymbol{w}')_+\|_2
    \leq\|\boldsymbol{w}-\boldsymbol{w}'\|_2 \\
    \leq& L\,\|\sigma(\boldsymbol{X})-\sigma(\boldsymbol{X}')\|_2
    \leq L\,\|\boldsymbol{X}-\boldsymbol{X}'\|_{\mathrm F}.
    \end{align*}
    The first inequality holds because the positive part is $1$-Lipschitz on $\mathbb{R}$, that is, $|(x)_+-(y)_+|\leq|x-y|$, and the second because $\varphi$ is $L$-Lipschitz.
    Both act entrywise, so neither introduces a factor depending on $d$. 
    The third is Mirsky's theorem~\cite{mirsky1960symmetric,horn2012matrix}.
    \item For (ii), let $L<1$. 
    By (i), $\mathcal{G}_{\varphi}$ is a contraction, so the Banach fixed-point theorem~\cite{granas2003fixed} gives a unique fixed point $\widehat{\boldsymbol{X}}^{\infty}$ and $\|\widehat{\boldsymbol{X}}^{(k)}-\widehat{\boldsymbol{X}}^{\infty}\|_{\mathrm F}\leq L^{k}\|\widehat{\boldsymbol{X}}^{(0)}-\widehat{\boldsymbol{X}}^{\infty}\|_{\mathrm F}$ for any initialization.
    Finally, every value of $\mathcal{G}_{\varphi}$ has the form $\boldsymbol{U}\operatorname{Diag}(\boldsymbol{v})\boldsymbol{V}^{\top}$ for some $\boldsymbol{v}\in\mathbb{R}^{d}$, and $\widehat{\boldsymbol{X}}^{\infty}$ is one of them, so it is diagonal in the singular basis of $\boldsymbol{Y}$.
\end{itemize}
\end{proof}

Table~\ref{tab:curvature-axis} applies Proposition~\ref{prop:curvature-axis} to the shrinkage rules and places them on a common axis indexed by $L$. 
Each $L$ is the largest absolute slope of $\varphi$.
NNM has $L=0$ and therefore reaches its fixed point in one step.
For WNNM, the slope $-\rho_{\mathrm W}/(t+\eta_{\mathrm W})^{2}$ is steepest at $t=0$, so $L=\rho_{\mathrm W}/\eta_{\mathrm W}^{2}$ lies far above one, and the fixed point is not unique in general.
For instance, if $2\sqrt{\rho_{\mathrm W}}\leq\sigma_1(\boldsymbol{Y})<\rho_{\mathrm W}/\eta_{\mathrm W}$, then $\mathcal{G}_{\varphi}$ has at least three fixed points, namely the zero matrix and the two rank-one matrices $\boldsymbol{U}\operatorname{Diag}(x,0,\ldots,0)\boldsymbol{V}^{\top}$ whose leading singular value $x>0$ solves $x+\rho_{\mathrm W}/(x+\eta_{\mathrm W})=\sigma_1(\boldsymbol{Y})$.
SCAD and MCP lie in the contraction regime $L<1$, where a smaller $L$ guarantees faster convergence, so MCP contracts faster than SCAD for the same $a$.
Hard thresholding, the case $a=1$ of the MCP weight function, sits at the boundary $L=1$.
Proposition~\ref{prop:curvature-axis} thus guarantees a unique fixed point for NNM, SCAD, and MCP, but not for hard thresholding or WNNM.
The following remark shows that this boundary is sharp.

\begin{table}[t]
\centering
\caption{Weight functions of the shrinkage rules, their Lipschitz constants, and the
fixed-point behavior of $\mathcal{G}_{\varphi}$.}
\label{tab:curvature-axis}
\footnotesize
\setlength{\tabcolsep}{4pt}
\begin{tabular}{@{}llll@{}}
\toprule
Rule & $\varphi(t)$ & $L$ & Fixed point \\
\midrule
NNM & $\lambda$ & $0$ & unique \\
WNNM & $\rho_{\mathrm W}/(t+\eta_{\mathrm W})$
& $\rho_{\mathrm W}/\eta_{\mathrm W}^{2}$ & not unique \\
SCAD ($a>2$) & $\min\{\lambda,(a\lambda-t)_+/(a{-}1)\}$ & $1/(a-1)$ & unique \\
MCP ($a>1$) & $(\lambda-t/a)_+$ & $1/a$ & unique \\
Hard thresholding & $(\lambda-t)_+$ & $1$ & not unique \\
\bottomrule
\end{tabular}
\end{table}

\begin{rem}[Tightness of the contraction bound]\label{rem:sharpness}
The constant in Proposition~\ref{prop:curvature-axis}(i) and the rate in (ii) are attained, and the condition $L<1$ in (ii) is tight, since the fixed point can already fail to be unique at its boundary $L=1$. 
All three facts are exhibited by the weight functions $\varphi_{\ell}(t)=(\lambda-\ell t)_+$ with $\ell>0$, whose Lipschitz constant is $\ell$.
For $\ell<1$, $\varphi_{\ell}$ is the derivative of MCP with $a=1/\ell$, and $\varphi_1=(\lambda-t)_+$ is the hard-thresholding weight function of Table~\ref{tab:curvature-axis}.
When $s_1>\lambda$, the affine branch $\varphi_{\ell}(x)=\lambda-\ell x$ makes $\mathcal{G}_{\varphi_{\ell}}$ map a leading singular value $x\in(0,\lambda/\ell)$ to $s_1-\lambda+\ell x$, so the map has slope exactly $\ell$ and attains both the constant and the rate, as the supplementary material verifies with explicit matrices.
If $\ell=1$, $s_1=\lambda$, and $s_i\leq\lambda$ for $i>1$, every $\boldsymbol{U}\operatorname{Diag}(x,0,\ldots,0)\boldsymbol{V}^{\top}$ with $x\in[0,\lambda]$ is a fixed point of $\mathcal{G}_{\varphi_1}$.
\end{rem}

Since the condition $L<1$ cannot be relaxed in general, we impose it on the penalty.

\begin{assumption}[Maximum concavity]\label{assu:curvature}
The derivative $p'_{\lambda}$ is $L_p$-Lipschitz on $[0,\infty)$ with $L_p<1$, where $L_p$ is the constant $L$ of Proposition~\ref{prop:curvature-axis} for $\varphi=p'_{\lambda}$.
\end{assumption}

\begin{rem}[Scope of the concavity condition]\label{rem:curvature}
Because $p'_{\lambda}$ is Lipschitz, it is differentiable almost everywhere, and the maximum concavity $L_p$ equals the essential supremum of $|p''_{\lambda}|$ on $[0,\infty)$.
The condition therefore restricts only the shape of the penalty and involves no property of the data.
It excludes hard thresholding, the MCP formula with $a=1$, which satisfies Assumption~\ref{assu:penalty} with $\alpha=1$ and $c=1/2$ but has $L_p=1$.
It retains SCAD and MCP over their entire admissible ranges, since the values in Table~\ref{tab:curvature-axis} give $1/(a-1)<1$ for $a>2$ and $1/a<1$ for $a>1$.
At the default $a=3.7$, these values are $0.370$ and $0.270$.
\end{rem}

We now apply Proposition~\ref{prop:curvature-axis} to the AWNNM iteration~\eqref{eq:mm-iteration} under Assumption~\ref{assu:curvature}.

\begin{thm}[Global contraction of the AWNNM iteration]\label{thm:contraction}
Suppose Assumptions~\ref{assu:penalty} and~\ref{assu:curvature} hold. 
Then $\mathcal{G}$ is a contraction with modulus $L_p<1$, that is,
\[
\|\mathcal{G}(\boldsymbol{X})-\mathcal{G}(\boldsymbol{X}')\|_{\mathrm{F}}\leq L_p\,\|\boldsymbol{X}-\boldsymbol{X}'\|_{\mathrm{F}}\quad\text{for all }\boldsymbol{X},\boldsymbol{X}'\in\mathbb{R}^{m\times n}.
\]
Consequently, $\mathcal{G}$ has a unique fixed point $\widehat{\boldsymbol{X}}^{\infty}$, and for any initialization the iterates satisfy $\|\widehat{\boldsymbol{X}}^{(k)}-\widehat{\boldsymbol{X}}^{\infty}\|_{\mathrm{F}}\leq L_p^{k}\|\widehat{\boldsymbol{X}}^{(0)}-\widehat{\boldsymbol{X}}^{\infty}\|_{\mathrm{F}}$. 
\end{thm}

\begin{proof}
Since $p'_{\lambda}$ is Lipschitz, it is continuous, so $\partial^{+}p_{\lambda}(t)=\{p'_{\lambda}(t)\}$ for every $t>0$, and Assumption~\ref{assu:penalty} gives $p'_{\lambda}(0)=\lambda$.  
The weights of Algorithm~\ref{alg:MM} are therefore uniquely determined, and $\mathcal{G}=\mathcal{G}_{\varphi}$ with $\varphi=p'_{\lambda}$, whose constant in Proposition~\ref{prop:curvature-axis} is $L_p$ by Assumption~\ref{assu:curvature}.  
Parts (i) and (ii) of Proposition~\ref{prop:curvature-axis} then give the contraction, the unique fixed point, and linear convergence with rate $L_p$. 
\end{proof}

We next show that the same condition $L_p<1$ makes $F_{\lambda}$ strongly convex, so that the fixed point in Theorem~\ref{thm:contraction} is the global minimizer of \eqref{eq:nonconvex-objective} and the optimality gap decays linearly.

\begin{thm}[Strong convexity and linear convergence]\label{thm:linear}
Suppose Assumptions~\ref{assu:penalty} and~\ref{assu:curvature} hold and set $\mu\coloneqq1-L_p>0$.  
Then the following hold.
\begin{enumerate}
\item[(i)] $F_{\lambda}$ is $\mu$-strongly convex and has a unique global minimizer.
\item[(ii)] The fixed point $\widehat{\boldsymbol{X}}^{\infty}$ of $\mathcal{G}$ is the global minimizer of $F_{\lambda}$, so $F_{\lambda}^{\star}\coloneqq\min_{\boldsymbol{X}}F_{\lambda}(\boldsymbol{X})=F_{\lambda}(\widehat{\boldsymbol{X}}^{\infty})$.
\item[(iii)] $F_{\lambda}$ grows quadratically around its minimizer,
\[
F_{\lambda}(\boldsymbol{X})-F_{\lambda}^{\star}\geq\tfrac{\mu}{2}\|\boldsymbol{X}-\widehat{\boldsymbol{X}}^{\infty}\|_{\mathrm{F}}^{2}
\quad\text{for all }\boldsymbol{X}\in\mathbb{R}^{m\times n}.
\]
\item[(iv)] For every initialization and every $k\geq1$,
\begin{multline}
F_{\lambda}(\widehat{\boldsymbol{X}}^{(k)})-F_{\lambda}^{\star}
+\tfrac12\|\widehat{\boldsymbol{X}}^{(k)}
-\widehat{\boldsymbol{X}}^{\infty}\|_{\mathrm{F}}^{2}\\
\leq\tfrac{L_p}{2}\|\widehat{\boldsymbol{X}}^{(k-1)}
-\widehat{\boldsymbol{X}}^{\infty}\|_{\mathrm{F}}^{2},
\label{eq:mm-gap}
\end{multline}
and consequently
\begin{equation}
F_{\lambda}(\widehat{\boldsymbol{X}}^{(k)})-F_{\lambda}^{\star}
\leq\tfrac12\,L_p^{2k-1}\,
\|\widehat{\boldsymbol{X}}^{(0)}-\widehat{\boldsymbol{X}}^{\infty}\|_{\mathrm{F}}^{2}.
\label{eq:obj-linear}
\end{equation}
\end{enumerate}
\end{thm}

\begin{proof}
We sketch the four parts here and give the full proof in the supplementary material.
For (i), adding $\tfrac{L_p}{2}t^{2}$ to $p_{\lambda}$ gives a convex nondecreasing function, so $F_{\lambda}$ is $\tfrac{\mu}{2}\|\boldsymbol{X}\|_{\mathrm F}^{2}$ plus a convex spectral function and an affine term.
For (ii), von Neumann's trace inequality~\cite{vonneumann1937some,horn2012matrix} reduces the minimization to the scalar problems $\min_{x\geq0}\tfrac12(x-s_i)^{2}+p_{\lambda}(x)$, whose optimality conditions are the fixed-point equations of $\mathcal{G}$.
Part (iii) follows from (i) and (ii).
For (iv), the iterates and the minimizer are diagonal in the singular basis of $\boldsymbol{Y}$, that is, of the form $\boldsymbol{U}\operatorname{Diag}(\boldsymbol{x})\boldsymbol{V}^{\top}$ with $\boldsymbol{x}\geq\boldsymbol{0}$.
On such matrices, the surrogate $\overline{F}(\cdot\mid\widehat{\boldsymbol{X}}^{(k-1)})$ is a $1$-strongly convex function of $\boldsymbol{x}$, although it need not be convex on all of $\mathbb{R}^{m\times n}$.
The $L_p$-Lipschitz continuity of $p'_{\lambda}$ then bounds its majorization gap by the same $L_p$ that controls the contraction.
\end{proof}

\begin{rem}[Rate and stopping certificate]\label{rem:linear}
Theorem~\ref{thm:linear} turns the fixed-point statement of Theorem~\ref{thm:contraction} into a rate for the optimization problem~\eqref{eq:nonconvex-objective}. 
Whereas majorization--minimization guarantees only monotone descent in general, here the iterates converge linearly with rate $L_p$ and the optimality gap with rate $L_p^{2}$, from any initialization and with constants free of $m$, $n$, and $r$.
Consecutive iterates also give a computable stopping certificate.
With $\Delta_k=\|\widehat{\boldsymbol{X}}^{(k)}-\widehat{\boldsymbol{X}}^{(k-1)}\|_{\mathrm F}$, Theorem~\ref{thm:contraction} and the triangle inequality give the first bound below, and \eqref{eq:mm-gap} with $\|\widehat{\boldsymbol{X}}^{(k-1)}-\widehat{\boldsymbol{X}}^{\infty}\|_{\mathrm F}\leq\Delta_k/(1-L_p)$ gives the second,
\begin{align*}
\|\widehat{\boldsymbol{X}}^{(k)}\!\!\!-\widehat{\boldsymbol{X}}^{\infty}\|_{\mathrm F}\!\leq\!\tfrac{L_p}{1-L_p}\,\Delta_k, \ 
F_{\lambda}(\widehat{\boldsymbol{X}}^{(k)}\!)\!-\!F_{\lambda}^{\star}\leq\tfrac{L_p}{2(1-L_p)^{2}}\,\Delta_k^{2}.
\end{align*}
Both bounds use only consecutive iterates, so the distance to the minimizer and the optimality gap can be certified without knowing $\widehat{\boldsymbol{X}}^{\infty}$ or $F_{\lambda}^{\star}$.
\end{rem}

\subsection{Oracle Property}
\label{sec:oracle}

Theorems~\ref{thm:contraction} and~\ref{thm:linear} hold for every observation and identify the fixed point of the iteration as the global minimizer of~\eqref{eq:nonconvex-objective}. 
We now show that, under a minimum signal strength condition, this fixed point is the oracle estimator $\boldsymbol{Y}_r=\boldsymbol{U}\operatorname{Diag}(s_1,\ldots,s_r,0,\ldots,0)\boldsymbol{V}^{\top}$, which an oracle knowing $r$ would compute.
The condition is stated as follows.

\begin{assumption}[Minimum signal strength]\label{assu:signal}
The threshold satisfies $\lambda\geq\varepsilon$, and the signal gap $\sigma_r(\boldsymbol{X}^{*})\geq\alpha\lambda+\varepsilon$ holds, with $\alpha$ from Assumption~\ref{assu:penalty}.
\end{assumption}

Assumption~\ref{assu:signal} is the matrix analogue of the minimum signal strength condition used for folded-concave penalties in sparse estimation~\cite{zhang2010nearly,fan2014strong,gui2016towards}, with the smallest signal singular value $\sigma_r(\boldsymbol{X}^{*})$ in place of the smallest nonzero coefficient. 
The first condition places the threshold above the noise level, so that every noise singular value of $\boldsymbol{Y}$ is thresholded to zero. 
The second condition places every signal singular value of $\boldsymbol{Y}$ beyond $\alpha\lambda$, where the penalty is flat and leaves it unshrunk.

\begin{thm}[Oracle rate under minimum signal strength]\label{thm:oracle-rate}
Suppose Assumptions~\ref{assu:penalty}, \ref{assu:curvature}, and~\ref{assu:signal} hold. 
Then $\widehat{\boldsymbol{X}}^{\infty}=\boldsymbol{Y}_r$ and
\[
\|\widehat{\boldsymbol{X}}^{\infty}-\boldsymbol{X}^{*}\|_{\mathrm{F}}
\leq2\sqrt{2r}\,\varepsilon .
\]
Consequently, for any initialization and every $k\geq0$,
\[
\|\widehat{\boldsymbol{X}}^{(k)}-\boldsymbol{X}^{*}\|_{\mathrm{F}}\leq L_p^{k}\|\widehat{\boldsymbol{X}}^{(0)}-\widehat{\boldsymbol{X}}^{\infty}\|_{\mathrm{F}}+2\sqrt{2r}\,\varepsilon .
\]
In addition, if $\boldsymbol{E}$ has i.i.d.\ mean-zero sub-Gaussian entries with variance proxy $\sigma^2$, then for any $\eta\in(0,1)$ the bound $\|\boldsymbol{E}\|_2\leq\varepsilon_{\eta}\coloneqq C\sigma(\sqrt m+\sqrt n+\sqrt{\log(1/\eta)})$ holds with probability at least $1-\eta$, where $C$ is an absolute constant. 
If Assumption~\ref{assu:signal} holds with $\varepsilon=\varepsilon_{\eta}$, then, with the same probability,
\[
\|\widehat{\boldsymbol{X}}^{\infty}-\boldsymbol{X}^{*}\|_{\mathrm{F}}
\leq2\sqrt{2r}\,\varepsilon_{\eta}=O\big(\sigma\sqrt{r(m+n)}\big)
\]
for fixed $\eta$.
\end{thm}

\begin{proof}
By Theorem~\ref{thm:contraction}, $\widehat{\boldsymbol{X}}^{\infty}$ is diagonal in the singular basis of $\boldsymbol{Y}$, and its diagonal solves the scalar fixed-point equations $x_i=(s_i-p'_{\lambda}(x_i))_+$. 
Each right-hand side is $L_p$-Lipschitz in $x_i$ with $L_p<1$, so each equation has a unique solution.
For $i>r$, Weyl's inequality~\cite{weyl1912asymptotische,horn2012matrix} gives $s_i\leq\sigma_{r+1}(\boldsymbol{X}^{*})+\varepsilon=\varepsilon\leq\lambda$, so $x_i=0$ is the solution because $p'_{\lambda}(0)=\lambda$. 
For $i\leq r$, Weyl's inequality and the signal gap give $s_i\geq\sigma_r(\boldsymbol{X}^{*})-\varepsilon\geq\alpha\lambda$, so $p'_{\lambda}(s_i)=0$ by Assumption~\ref{assu:penalty} and $x_i=s_i$ is the solution. 
Hence $\widehat{\boldsymbol{X}}^{\infty}=\boldsymbol{Y}_r$. 
Since $\operatorname{rank}(\boldsymbol{Y}_r-\boldsymbol{X}^{*})\leq2r$ and $\|\boldsymbol{Y}_r-\boldsymbol{X}^{*}\|_2\leq\|\boldsymbol{Y}_r-\boldsymbol{Y}\|_2+\|\boldsymbol{E}\|_2=s_{r+1}+\|\boldsymbol{E}\|_2\leq2\varepsilon$, we obtain $\|\boldsymbol{Y}_r-\boldsymbol{X}^{*}\|_{\mathrm F}\leq\sqrt{2r}\,\|\boldsymbol{Y}_r-\boldsymbol{X}^{*}\|_2\leq2\sqrt{2r}\,\varepsilon$.
The bound on the iterates follows from Theorem~\ref{thm:contraction} and the triangle inequality, and the sub-Gaussian statement from the standard spectral-norm bound for matrices with independent sub-Gaussian entries.
\end{proof}

When the signal gap fails but $\lambda\geq\varepsilon$ still holds, the tail coordinates of $\widehat{\boldsymbol{X}}^{\infty}$ still vanish, whereas its leading coordinates may be shrunk.
The following corollary bounds the error that this shrinkage adds.

\begin{cor}[Error bound without the signal gap]\label{cor:no-gap}
Suppose Assumptions~\ref{assu:penalty} and~\ref{assu:curvature} hold and $\lambda\geq\varepsilon$.  
Let
\[
B_{\infty}\coloneqq\Big(\sum_{i\leq r}
p'_{\lambda}\big(\sigma_i(\widehat{\boldsymbol{X}}^{\infty})\big)^2\Big)^{1/2}
\]
be the norm of the weights that the fixed point still applies to its leading components. 
Then $B_{\infty}\leq\sqrt r\,\lambda$, with $B_{\infty}=0$ under Assumption~\ref{assu:signal}, and for any initialization and every $k\geq0$,
\begin{align*}
\|\widehat{\boldsymbol{X}}^{\infty}-\boldsymbol{X}^*\|_{\mathrm F}
&\leq2\sqrt{2r}\,\varepsilon+B_{\infty},\\
\|\widehat{\boldsymbol{X}}^{(k)}-\boldsymbol{X}^*\|_{\mathrm F}
&\leq L_p^k\|\widehat{\boldsymbol{X}}^{(0)}-\widehat{\boldsymbol{X}}^{\infty}\|_{\mathrm F}+2\sqrt{2r}\,\varepsilon+B_{\infty}.
\end{align*}
\end{cor}

\begin{proof}
As in the proof of Theorem~\ref{thm:oracle-rate}, $\widehat{\boldsymbol{X}}^{\infty}$ is diagonal in the singular basis of $\boldsymbol{Y}$ with diagonal $\boldsymbol{x}^{\infty}$, and $\lambda\geq\varepsilon$ gives $x_i^{\infty}=0$ for $i>r$. 
For $i\leq r$, the fixed-point equation gives $s_i-x_i^{\infty}=p'_{\lambda}(x_i^{\infty})$ if $x_i^{\infty}>0$ and $0\leq s_i\leq p'_{\lambda}(0)$ if $x_i^{\infty}=0$, so $0\leq s_i-x_i^{\infty}\leq p'_{\lambda}(x_i^{\infty})$ in both cases. 
Since $\sigma_i(\widehat{\boldsymbol{X}}^{\infty})=x_i^{\infty}$, this gives $\|\widehat{\boldsymbol{X}}^{\infty}-\boldsymbol{Y}_r\|_{\mathrm F}\leq B_{\infty}$.
The bound $\|\boldsymbol{Y}_r-\boldsymbol{X}^{*}\|_{\mathrm F}\leq2\sqrt{2r}\,\varepsilon$ from the proof of Theorem~\ref{thm:oracle-rate} does not use the signal gap, and the triangle inequality yields the first inequality. 
The second follows from Theorem~\ref{thm:contraction}.  
Finally, $B_{\infty}\leq\sqrt r\,\lambda$ because $p'_{\lambda}\leq\lambda$. 
Under Assumption~\ref{assu:signal}, Theorem~\ref{thm:oracle-rate} gives $x_i^{\infty}=s_i\geq\alpha\lambda$ for $i\leq r$, and $p'_{\lambda}$ vanishes on $[\alpha\lambda,\infty)$ by Assumption~\ref{assu:penalty}, so $B_{\infty}=0$.
\end{proof}

The residual shrinkage $B_{\infty}$ thus lies between zero, its value under Assumption~\ref{assu:signal}, and the bias $\sqrt r\,\lambda$ of NNM.

\begin{rem}[Relation to local linear approximation]\label{rem:lla}
The map $\mathcal{G}$ is the matrix instance of the local linear approximation (LLA) of~\cite{zou2008onestep}.
Theorem~\ref{thm:oracle-rate} is the low-rank counterpart of the strong oracle property of~\cite{fan2014strong} and of the stationary-point guarantees of~\cite{loh2015regularized}, and like them it requires a minimum signal strength condition.
In sparse estimation, those analyses show under conditions on the design that LLA iterates or stationary points reach or approach the oracle, with constants that depend on the dimension, the sparsity, and the design.
Theorem~\ref{thm:contraction} instead holds for every observation and gives a global contraction whose modulus $L_p$ involves no matrix dimension.
This dimension-free modulus reflects the denoising setting, in which the design is the identity and the problem separates in the singular basis of $\boldsymbol{Y}$.
\end{rem}

\subsection{Bias--Noise Decomposition}
\label{sec:bias-noise}

We now compare a single weighted-SVT step under the NNM, WNNM, and folded-concave weights on the same observation.
The following lemma bounds the error of any such step by the error of the oracle estimator and two additional terms.
A bias term comes from shrinking the leading components, and a tail term comes from the noise retained beyond rank $r$.

\begin{lem}[Error decomposition for weighted SVT]\label{lem:wsvt-perturbation}
For any nonnegative weights $w_1,\ldots,w_d$,
\begin{multline*}
\|\mathcal{T}_{\boldsymbol{w}}(\boldsymbol{Y})-\boldsymbol{X}^{*}\|_{\mathrm{F}}\leq2\sqrt{2r}\,\varepsilon+\Big(\sum_{i\leq r}w_i^{2}\Big)^{1/2}\\
+\Big(\sum_{i>r}(\sigma_i(\boldsymbol{Y})-w_i)_+^{2}\Big)^{1/2}.
\end{multline*}
\end{lem}

\begin{proof}
The proof of Theorem~\ref{thm:oracle-rate} gives $\|\boldsymbol{Y}_r-\boldsymbol{X}^{*}\|_{\mathrm F}\leq2\sqrt{2r}\,\varepsilon$ without using the signal gap.
The matrix $\mathcal{T}_{\boldsymbol{w}}(\boldsymbol{Y})-\boldsymbol{Y}_r$ is diagonal in the singular basis of $\boldsymbol{Y}$, with entries of magnitude $\min\{s_i,w_i\}\leq w_i$ for $i\leq r$ and $(s_i-w_i)_+$ for $i>r$.  
Bounding the Frobenius norms of the two blocks separately and applying the triangle inequality gives the claim.
\end{proof}

We next evaluate the bias and tail terms for the NNM, WNNM, and folded-concave weights.

\begin{thm}[Error bounds for NNM, WNNM, and folded-concave weights]\label{thm:bias-noise}
Let $\widetilde{s}_1\geq\cdots\geq\widetilde{s}_d\geq0$ be a reference spectrum, such as $\widetilde{s}_i=\sigma_i(\widehat{\boldsymbol{X}}^{(k-1)})$ in Algorithm~\ref{alg:MM} or $\widetilde{s}_i=\sigma_i(\widehat{\boldsymbol{X}}^{\infty})$ at its fixed point.
For $\tau\geq0$, let
\[
N_{\tau}(\boldsymbol{Y})=\Big(\sum_{i>r}(\sigma_i(\boldsymbol{Y})-\tau)_+^2\Big)^{1/2}
\]
denote the noise energy that survives a threshold at level $\tau$.
Then the following hold.
\begin{enumerate}
\item[(i)] For the NNM weights $w_i^{\mathrm{nnm}}=\lambda$,
\begin{equation}
\|\mathcal{T}_{\boldsymbol{w}^{\mathrm{nnm}}}(\boldsymbol{Y})-\boldsymbol{X}^{*}\|_{\mathrm{F}}\leq2\sqrt{2r}\,\varepsilon+\sqrt{r}\,\lambda+N_{\lambda}(\boldsymbol{Y}).
\label{eq:nnm-bound}
\end{equation}
\item[(ii)] For the WNNM weights $w_i^{\mathrm W}=\rho_{\mathrm W}/(\widetilde{s}_i+\eta_{\mathrm W})$,
\begin{equation}
\|\mathcal{T}_{\boldsymbol{w}^{\mathrm W}}(\boldsymbol{Y})-\boldsymbol{X}^{*}\|_{\mathrm F}\leq2\sqrt{2r}\,\varepsilon+B_{\mathrm W}+R_{\mathrm W},
\label{eq:wnnm-bound}
\end{equation}
where $B_{\mathrm W}=(\sum_{i\leq r}(w_i^{\mathrm W})^2)^{1/2}$ is the bias term and $R_{\mathrm W}=(\sum_{i>r}(\sigma_i(\boldsymbol{Y})-w_i^{\mathrm W})_+^2)^{1/2}$ is the tail term.
\item[(iii)] For the folded-concave weights $w_i^{p}=p'_{\lambda}(\widetilde{s}_i)$, if $\widetilde{s}_i\geq\alpha\lambda$ for $i\leq r$ and $\widetilde{s}_i\leq c\lambda$ for $i>r$, with $\alpha$ and $c$ from Assumption~\ref{assu:penalty}, then
\begin{equation}
\|\mathcal{T}_{\boldsymbol{w}^{p}}(\boldsymbol{Y})-\boldsymbol{X}^{*}\|_{\mathrm{F}}\leq2\sqrt{2r}\,\varepsilon+N_{\lambda/2}(\boldsymbol{Y}).
\label{eq:scad-bound}
\end{equation}
\end{enumerate}
Consequently, the WNNM bound is smaller than the NNM bound whenever $B_{\mathrm W}+R_{\mathrm W}<\sqrt r\,\lambda+N_{\lambda}(\boldsymbol{Y})$.
Under the conditions of (iii), the folded-concave bound is smaller than the NNM bound whenever $N_{\lambda/2}(\boldsymbol{Y})-N_{\lambda}(\boldsymbol{Y})<\sqrt{r}\,\lambda$ and smaller than the WNNM bound whenever $N_{\lambda/2}(\boldsymbol{Y})<B_{\mathrm W}+R_{\mathrm W}$.
In particular, if $\sigma_i(\boldsymbol{Y})\leq\lambda/2$ for all $i>r$, both tail terms of \eqref{eq:nnm-bound} and \eqref{eq:scad-bound} vanish and the folded-concave bound improves on the NNM bound by $\sqrt r\,\lambda$.
\end{thm}
 
\begin{proof}
All three bounds follow from Lemma~\ref{lem:wsvt-perturbation}.
For the NNM weights, the bias term is $\sqrt r\,\lambda$ and the tail term is $N_{\lambda}(\boldsymbol{Y})$, which gives \eqref{eq:nnm-bound}.
For the WNNM weights, the two terms are $B_{\mathrm W}$ and $R_{\mathrm W}$ by definition, which gives \eqref{eq:wnnm-bound}.
For the folded-concave weights, Assumption~\ref{assu:penalty} gives $w_i^{p}=0$ for $i\leq r$ because $\widetilde{s}_i\geq\alpha\lambda$, and $w_i^{p}\geq p'_{\lambda}(c\lambda)\geq\lambda/2$ for $i>r$ because $\widetilde{s}_i\leq c\lambda$.
The bias term therefore vanishes, and the tail term is at most $N_{\lambda/2}(\boldsymbol{Y})$, which gives \eqref{eq:scad-bound}.
The three bounds share the first term $2\sqrt{2r}\,\varepsilon$, so subtracting them gives the comparisons.
\end{proof}

The WNNM weights are positive for every finite $\widetilde{s}_i$, so the bias term $B_{\mathrm W}$ stays positive.
When $\widetilde{s}$ satisfies the conditions of Theorem~\ref{thm:bias-noise}(iii), folded-concave weights instead remove the bias $\sqrt r\,\lambda$ paid by NNM and still threshold the tail at level $\lambda/2$ or above. 
The comparison with NNM thus trades the removed bias against the additional tail energy admitted between the levels $\lambda/2$ and $\lambda$.

\begin{rem}[Bounds and realized errors]\label{rem:bound-vs-error}
The comparisons above are between upper bounds, and realized errors can order the other way.
Suppose that $\boldsymbol{X}^{*}=s\,\boldsymbol{u}\boldsymbol{v}^{\top}$ with unit vectors $\boldsymbol{u},\boldsymbol{v}$, and that the noise $\boldsymbol{E}=e\,\boldsymbol{u}\boldsymbol{v}^{\top}$ is aligned with the signal, with $\lambda/2<e\leq\lambda$ and $s+e\geq a\lambda$.
NNM then has error $\lambda-e$, whereas SCAD leaves the leading singular value unshrunk and has the larger error $e$, although \eqref{eq:scad-bound} is smaller than \eqref{eq:nnm-bound} by $\lambda$.
The NNM bias partly cancels the aligned noise, which a triangle-inequality bound cannot capture.
\end{rem}

%% file: sec/4_Method.tex
\section{Application to Hyperspectral and Video Denoising}
\label{sec:denoising}

In this section, we apply the AWNNM estimator to the denoising of hyperspectral, multispectral, and video data.  
We first describe how these data are converted into the matrices processed by Algorithm~\ref{alg:MM} and then present the resulting denoising algorithm.

\subsection{Matrix Representations}
\label{sec:representations}

We map the noisy data $\underline{\boldsymbol{Y}}$ to a collection of matrices $\mathcal{R}(\underline{\boldsymbol{Y}})=\{\boldsymbol{Y}_g\}_{g=1}^{G}$ through a representation operator $\mathcal{R}$ and treat each $\boldsymbol{Y}_g$ as the observation matrix $\boldsymbol{Y}$ in~\eqref{eq:observation-model}.
For a hyperspectral or multispectral cube $\underline{\boldsymbol{Y}}\in\mathbb{R}^{H\times W\times B}$, we stack the vectorized bands as the columns of the spatial--spectral Casorati matrix $\boldsymbol{Y}\in\mathbb{R}^{HW\times B}$, which is the global unfolding.
For a video clip $\underline{\boldsymbol{Y}}\in\mathbb{R}^{H\times W\times T}$, we stack the vectorized frames in the same way, which gives $\boldsymbol{Y}\in\mathbb{R}^{HW\times T}$.
In both cases $G=1$, and $\mathcal{R}$ is a fixed rearrangement of the entries.

For a hyperspectral cube, we first project the cube onto its leading $B'$ spectral principal components, which gives $\underline{\boldsymbol{Y}}'\in\mathbb{R}^{H\times W\times B'}$. 
Let $\mathcal{P}_u$ extract the $P\times P\times B'$ patch of $\underline{\boldsymbol{Y}}'$ at position $u$.  
For each reference position, a block-matching search~\cite{dabov2007image} returns $n_g$ similar positions $u_{g,1},\ldots,u_{g,n_g}$, and the group matrix is
\[
\boldsymbol{Y}_g=\big[\operatorname{vec}(\mathcal{P}_{u_{g,1}}\underline{\boldsymbol{Y}}'),\ldots,
\operatorname{vec}(\mathcal{P}_{u_{g,n_g}}\underline{\boldsymbol{Y}}')\big]
\in\mathbb{R}^{P^2B'\times n_g}.
\]
The projection basis and the positions depend on the data, and the deterministic results of Section~\ref{sec:convergence} hold for each $\boldsymbol{Y}_g$ given these choices.

\subsection{Denoising Algorithm}
\label{sec:pipeline}

We apply Algorithm~\ref{alg:MM} to each matrix $\boldsymbol{Y}_g$ and map the estimates back to the data domain through an operator $\mathcal{F}$. 
A global unfolding is folded back by the inverse rearrangement. 
For patch groups, each column is returned to its patch position, and overlapping estimates are aggregated.
The result is then mapped from the $B'$ principal components back to the $B$ bands. 
Algorithm~\ref{alg:structured-denoising} summarizes the complete procedure.

\begin{algorithm}[t]
\caption{Denoising algorithm for hyperspectral and video data}
\label{alg:structured-denoising}
\KwIn{Data $\underline{\boldsymbol{Y}}$, operators $\mathcal{R},\mathcal{F}$, penalty $p_{\lambda}$,
budget $K$}
\KwOut{Denoised data $\widehat{\underline{\boldsymbol{X}}}$}
$\{\boldsymbol{Y}_g\}_{g=1}^{G}\leftarrow\mathcal{R}(\underline{\boldsymbol{Y}})$\;
\For{$g=1,\ldots,G$}{
    $\widehat{\boldsymbol{X}}_g\leftarrow$Algorithm~\ref{alg:MM}$(\boldsymbol{Y}_g,p_{\lambda},K)$\;
}
$\widehat{\underline{\boldsymbol{X}}}\leftarrow\mathcal{F}\big(\{\widehat{\boldsymbol{X}}_g\}_{g=1}^{G}\big)$\;
\end{algorithm}

%% file: sec/5_Experiments.tex
\section{Numerical Experiments}
\label{sec:experiments}

In this section, we first verify the theoretical predictions on synthetic matrices and then evaluate the AWNNM estimator on hyperspectral denoising.
We further test it under non-i.i.d.\ noise and compare it with a learned denoiser.

\subsection{Experimental Setup}
\label{sec:exp-setup}

We compare four shrinkage rules, NNM~\cite{cai2010singular}, WNNM~\cite{gu2014weighted}, and SCAD- and MCP-AWNNM.
NNM and the two AWNNM variants share every step of Algorithm~\ref{alg:structured-denoising} except the weights in Algorithm~\ref{alg:MM}.
These rules are given the noise level $\sigma$, and unless stated otherwise $\lambda=\sigma(\sqrt m+\sqrt n)$, $a=3.7$, and $\eta_{\mathrm W}=10^{-12}$.
We use LRMR~\cite{zhang2014hyperspectral}, LRTV~\cite{he2015total}, and BM4D~\cite{maggioni2013nonlocal} as established hyperspectral baselines and HSDT-L~\cite{lai2023hybrid} as a learned reference.
We report the mean peak signal-to-noise ratio (MPSNR) and the mean structural similarity (MSSIM)~\cite{wang2004image}, both averaged over bands.
We also report the spectral angle mapper (SAM)~\cite{kruse1993spectral}, the angle in degrees between the estimated and clean spectra averaged over pixels, for which lower is better.
All methods are scored by the same evaluation code after their estimates are clipped to $[0,1]$.

\subsection{Convergence on Synthetic Matrices}
\label{sec:exp-synthetic}

\begin{figure}[!t]
\centering
\setlength{\tabcolsep}{0pt}
\begin{tabular}{cc}
\includegraphics[width=0.5\columnwidth]{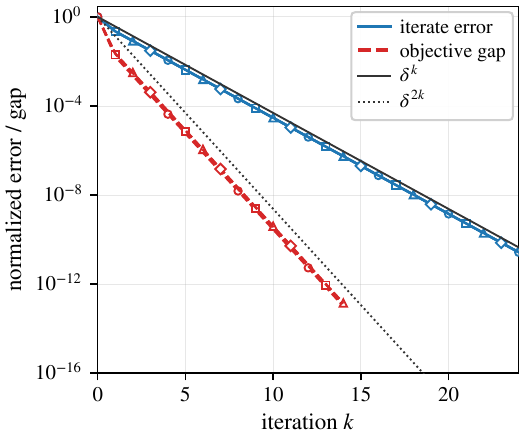} &
\includegraphics[width=0.5\columnwidth]{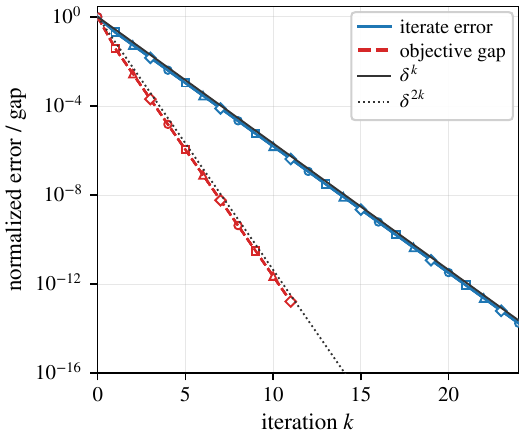} \\
(a) SCAD, $L_p=0.370$ & (b) MCP, $L_p=0.270$
\end{tabular}
\caption{Linear convergence of the AWNNM iteration at $a=3.7$.
Blue solid curves show the iterate error $\|\widehat{\boldsymbol{X}}^{(k)}-\widehat{\boldsymbol{X}}^{\infty}\|_{\mathrm F}$, and red dashed curves show the optimality gap $F_\lambda(\widehat{\boldsymbol{X}}^{(k)})-F_\lambda^{\star}$, both normalized by their initial values.
Each curve is the median over $20$ trials and four initializations for one matrix size, and the four sizes are marked by $\circ$, $\square$, $\triangle$, and $\diamond$.
Thin black lines show the predicted rates $L_p^{k}$ and $L_p^{2k}$ of Theorems~\ref{thm:contraction} and~\ref{thm:linear}.
The optimality-gap curves stop at $10^{-13}$, below which floating-point error becomes visible.}
\label{fig:s1-contraction}
\end{figure}

To expose the rates of Theorems~\ref{thm:contraction} and~\ref{thm:linear}, we place the signal singular values in the interval $(\lambda,a\lambda)$, where the update is affine with slope exactly $L_p$ (Remark~\ref{rem:sharpness}).
We set $\lambda=3$, draw $\sigma_i(\boldsymbol{X}^{*})$ uniformly from $[7,10.1]$, and rescale an i.i.d.\ Gaussian perturbation to $\|\boldsymbol{E}\|_2=1$.
The iteration starts from $\boldsymbol{Y}$, from $\boldsymbol{0}$, from the NNM estimate, or from a random Gaussian matrix.
We run both penalties on the matrix sizes $(m,n,r)\in\{(64,48,3),(128,96,6),(256,192,12),(384,256,16)\}$, with the four initializations and $20$ trials each.
All $640$ trajectories satisfy $\|\widehat{\boldsymbol{X}}^{(k)}-\widehat{\boldsymbol{X}}^{\infty}\|_{\mathrm F}\leq L_p\|\widehat{\boldsymbol{X}}^{(k-1)}-\widehat{\boldsymbol{X}}^{\infty}\|_{\mathrm F}$ at every step up to rounding error.
From the second step on, the ratio of consecutive iterate errors equals $L_p=0.3704$ for SCAD and $0.2703$ for MCP, as the affine update predicts, and the optimality gap contracts by the factor $L_p^{2}=0.1372$ and $0.0730$ per step.
The first step contracts faster, because the initialization need not lie on the affine branch and the noise components are removed at once.
In Fig.~\ref{fig:s1-contraction}, the curves of the four matrix sizes coincide to within $0.02$ decades for the iterate error and $0.15$ decades for the optimality gap, so the attained modulus does not depend on the dimensions.

We next test the tightness of the contraction bound with the weight functions $\varphi_{\ell}$ of Remark~\ref{rem:sharpness}, taking $\ell=L_p$.
For $L_p<1$, these are the MCP derivatives with $a=1/L_p$.
We sweep $L_p$ over a grid that covers $[0.1,0.98]$, the boundary $L_p=1$, and two points beyond it.
We take $(m,n,r)=(128,96,6)$, $\lambda=3$, the four initializations, and $20$ trials per grid point.
At every grid point below the boundary, the ratio of consecutive iterate errors equals $L_p$ up to rounding error, exceeding it by at most $4.3\times10^{-10}$, as Remark~\ref{rem:sharpness} predicts.
The iteration count to tolerance $10^{-10}$ rises from $13$ at $L_p=0.1$ to $1016$ at $L_p=0.98$, consistent with the scaling $\log(\mathrm{tol})/\log L_p$.
For every $L_p<1$, the four initializations reach a common fixed point in all $20$ trials, with the largest normalized distance between their fixed points below $5\times10^{-9}$.
From $L_p=1$ on, they reach different fixed points in every trial.
At $L_p=1$, the largest normalized distance equals $1.0$, which reflects the segment of fixed points in Remark~\ref{rem:sharpness}.
The full sweep is reported in the supplementary material.

\subsection{Estimation Accuracy on Synthetic Matrices}
\label{sec:exp-accuracy}

We first test the oracle property of Theorem~\ref{thm:oracle-rate}.
With $(m,n,r)=(128,96,6)$, $\|\boldsymbol{E}\|_2=1$, and $\lambda=1.35$, we sweep the normalized gap $\gamma=\sigma_r(\boldsymbol{X}^{*})/(a\lambda+\|\boldsymbol{E}\|_2)$, so that Assumption~\ref{assu:signal} holds with $\varepsilon=\|\boldsymbol{E}\|_2$ exactly when $\gamma\geq1$. 
For $\gamma\geq1$, every SCAD and MCP trial yields a rank-six fixed point that coincides with $\boldsymbol{Y}_r$ to the reporting tolerance, as Theorem~\ref{thm:oracle-rate} predicts. 
NNM stays at the distance $3.307$ from $\boldsymbol{Y}_r$ throughout, which equals its bias term $\sqrt r\,\lambda$ in Theorem~\ref{thm:bias-noise}(i).
The supplementary material reports the full sweep.
 
We then ask how often the folded-concave rules are the most accurate over a wider range of settings.
We sweep $280$ cells of a $400\times60$ matrix over the signal level $\sigma_1(\boldsymbol{X}^{*})/\|\boldsymbol{E}\|_2$, the rank, the threshold factor $\lambda/\|\boldsymbol{E}\|_2$, and two spectral-decay profiles, with $20$ trials per cell.
SCAD or MCP attains the lowest mean Frobenius error among the compared rules in $86$ cells.
This incidence rises with the signal level, from $4/40$ at level $2$ to $19/40$ at level $18$, and falls with the rank, from $20/56$ at $r=2$ to $13/56$ at $r=12$.
It also depends on the threshold factor, with $4/70$ at $1.0$ against $42/70$ at $1.35$.
In these cells, the folded-concave error is $48\%$ below that of NNM and $2.2\%$ below that of WNNM in median, and in $47$ of them it equals the oracle error.
WNNM attains the lowest error in the remaining $194$ cells.

\subsection{Hyperspectral Denoising}
\label{sec:exp-hsi}

We evaluate hyperspectral denoising on three standard cubes acquired by two sensors.
Pavia University~\cite{gamba2004collection} ($610\times340\times103$) comes from the ROSIS sensor, and Indian Pines~\cite{baumgardner2015indian} ($145\times145\times200$) and Salinas~\cite{grana2011scenes} ($512\times217\times204$) come from the AVIRIS sensor.
Each cube is scaled once to $[0,1]$ and corrupted with i.i.d.\ Gaussian noise.
We process it in both representations, nonlocal patch groups and the global unfolding.

\noindent\textit{Patch groups.} Grouping similar patches typically separates the leading spectrum of each group from a noise tail, as Assumption~\ref{assu:signal} requires. 
The patch groups use $6\times6$ spatial patches on the leading eight spectral principal components and $32$ patches per group, and Algorithm~\ref{alg:MM} runs $K=4$ iterations.
Theorem~\ref{thm:contraction} then bounds the remaining distance to the fixed point by $L_p^{4}$ times the initial distance, which is $1.9\%$ for SCAD and $0.5\%$ for MCP. 
Each rule is tuned over its own parameter.
NNM, SCAD, and MCP use the threshold factor $\{0.7,1.0,1.3\}$, and WNNM uses the constant $c_{\mathrm W}\in\{\sqrt2,2\sqrt2,3\sqrt2\}$ of~\cite{gu2014weighted}, to which the weight scale $\rho_{\mathrm W}$ is proportional.
Table~\ref{tab:hsi-patchgroup} reports the results at $\sigma\in\{0.05,0.10,0.15\}$ with three noise realizations. 
The folded-concave rules lead NNM in all nine cells, and the margin grows monotonically with $\sigma$ on every cube, from $0.85$ to $2.08$\,dB on Pavia University, from $0.36$ to $1.64$\,dB on Indian Pines, and from $0.71$ to $1.75$\,dB on Salinas. 
This growth is consistent with Theorems~\ref{thm:oracle-rate} and~\ref{thm:bias-noise}(i). 
Under the signal gap, the fixed point sheds the bias $\sqrt r\,\lambda$ that NNM pays on every retained component, and this bias grows with $\sigma$ because $\lambda$ is proportional to $\sigma$. 
MCP attains the highest MPSNR in eight of the nine cells and SCAD in the remaining one, and a folded-concave rule is best on MSSIM and SAM in every cell. 
The threshold factor selected for SCAD and MCP is the interior value $1.0$ in $17$ of the $18$ combinations of rule and cell.
WNNM trails NNM in all nine cells. 
On Salinas, it is $9.69$\,dB below MCP at $\sigma=0.15$, and across the three noise levels its MSSIM falls from $0.9211$ to $0.6111$, whereas that of MCP stays above $0.956$.

\begin{table*}[t]
\centering
\caption{MPSNR, MSSIM, and SAM of hyperspectral denoising on nonlocal patch groups, averaged over three noise realizations. 
Each rule is tuned over its own parameter. 
The best value of each metric in each row is in bold.}
\label{tab:hsi-patchgroup}
\footnotesize
\setlength{\tabcolsep}{4pt}
\begin{tabular}{@{}ll cccc cccc cccc@{}}
\toprule
& & \multicolumn{4}{c}{MPSNR (dB) $\uparrow$} & \multicolumn{4}{c}{MSSIM $\uparrow$} & \multicolumn{4}{c}{SAM ($^{\circ}$) $\downarrow$}\\
\cmidrule(lr){3-6}\cmidrule(lr){7-10}\cmidrule(lr){11-14}
Scene & $\sigma$ & NNM & WNNM & SCAD & MCP & NNM & WNNM & SCAD & MCP & NNM & WNNM & SCAD & MCP \\
\midrule
\multirow{3}{*}{Pavia U.} & 0.05 & $35.60$ & $35.20$ & $\mathbf{36.45}$ & $36.43$ & $0.9558$ & $0.9249$ & $\mathbf{0.9593}$ & $0.9583$ & $3.49$ & $4.72$ & $\mathbf{3.38}$ & $3.39$ \\
& 0.10 & $32.77$ & $30.89$ & $34.22$ & $\mathbf{34.50}$ & $0.9126$ & $0.7895$ & $\mathbf{0.9311}$ & $0.9279$ & $4.84$ & $8.52$ & $4.43$ & $\mathbf{4.40}$ \\
& 0.15 & $30.76$ & $27.85$ & $32.34$ & $\mathbf{32.84}$ & $0.8689$ & $0.6563$ & $\mathbf{0.9022}$ & $0.9006$ & $5.88$ & $12.02$ & $5.33$ & $\mathbf{5.14}$ \\
\midrule
\multirow{3}{*}{Indian Pines} & 0.05 & $41.99$ & $41.32$ & $42.27$ & $\mathbf{42.35}$ & $0.9471$ & $0.9342$ & $0.9486$ & $\mathbf{0.9499}$ & $2.82$ & $3.04$ & $\mathbf{2.74}$ & $2.77$ \\
& 0.10 & $39.70$ & $36.11$ & $40.57$ & $\mathbf{40.64}$ & $0.9189$ & $0.8395$ & $0.9272$ & $\mathbf{0.9282}$ & $3.38$ & $4.61$ & $3.25$ & $\mathbf{3.23}$ \\
& 0.15 & $37.80$ & $31.77$ & $39.12$ & $\mathbf{39.44}$ & $0.8897$ & $0.6872$ & $0.8943$ & $\mathbf{0.9058}$ & $3.88$ & $6.37$ & $3.50$ & $\mathbf{3.47}$ \\
\midrule
\multirow{3}{*}{Salinas} & 0.05 & $43.60$ & $39.58$ & $44.19$ & $\mathbf{44.31}$ & $0.9791$ & $0.9211$ & $\mathbf{0.9823}$ & $0.9820$ & $1.89$ & $3.16$ & $1.78$ & $\mathbf{1.75}$ \\
& 0.10 & $41.09$ & $34.54$ & $42.40$ & $\mathbf{42.75}$ & $0.9600$ & $0.7635$ & $0.9692$ & $\mathbf{0.9697}$ & $2.66$ & $5.80$ & $2.18$ & $\mathbf{2.16}$ \\
& 0.15 & $39.39$ & $31.45$ & $40.06$ & $\mathbf{41.14}$ & $0.9413$ & $0.6111$ & $0.9493$ & $\mathbf{0.9563}$ & $3.34$ & $8.33$ & $2.70$ & $\mathbf{2.51}$ \\
\bottomrule
\end{tabular}
\end{table*}

\begin{figure*}[t]
\centering
\setlength{\tabcolsep}{1.2pt}
\begin{tabular}{@{}c@{\hspace{3pt}}cccccc@{}}
 & Clean & Noisy & NNM & WNNM & SCAD & MCP \\
 &  & 20.77\,dB & 32.69\,dB & 34.64\,dB & 34.28\,dB & 34.56\,dB \\
\rotatebox{90}{\hspace{2.4em}estimate} &
\includegraphics[width=0.155\textwidth]{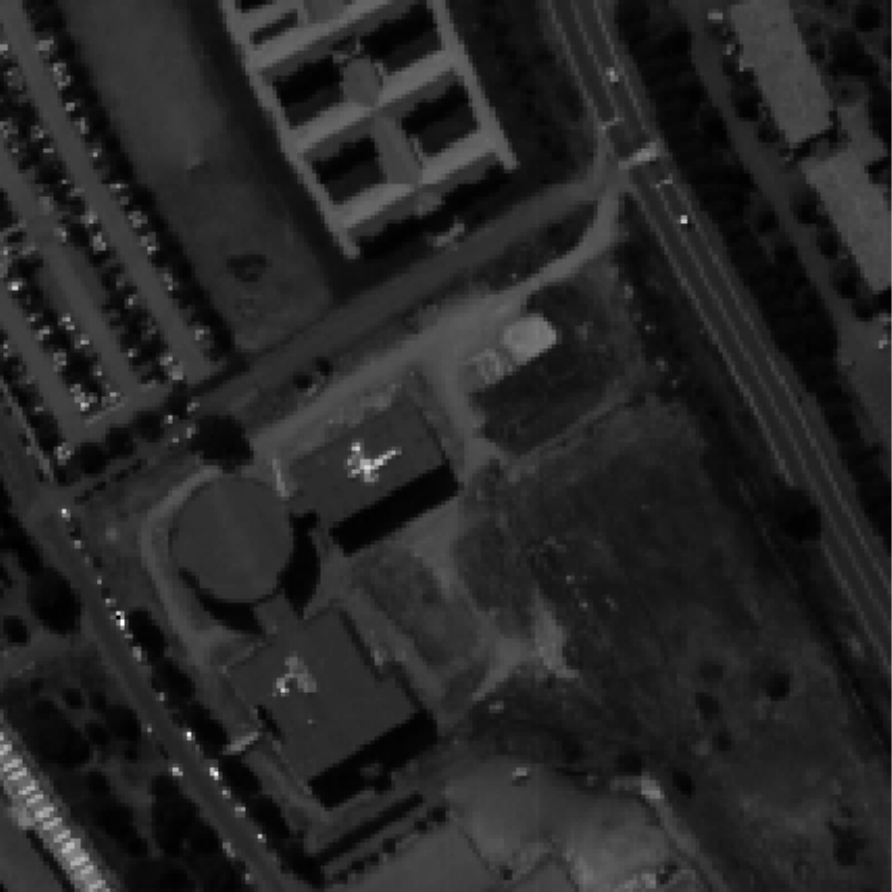} &
\includegraphics[width=0.155\textwidth]{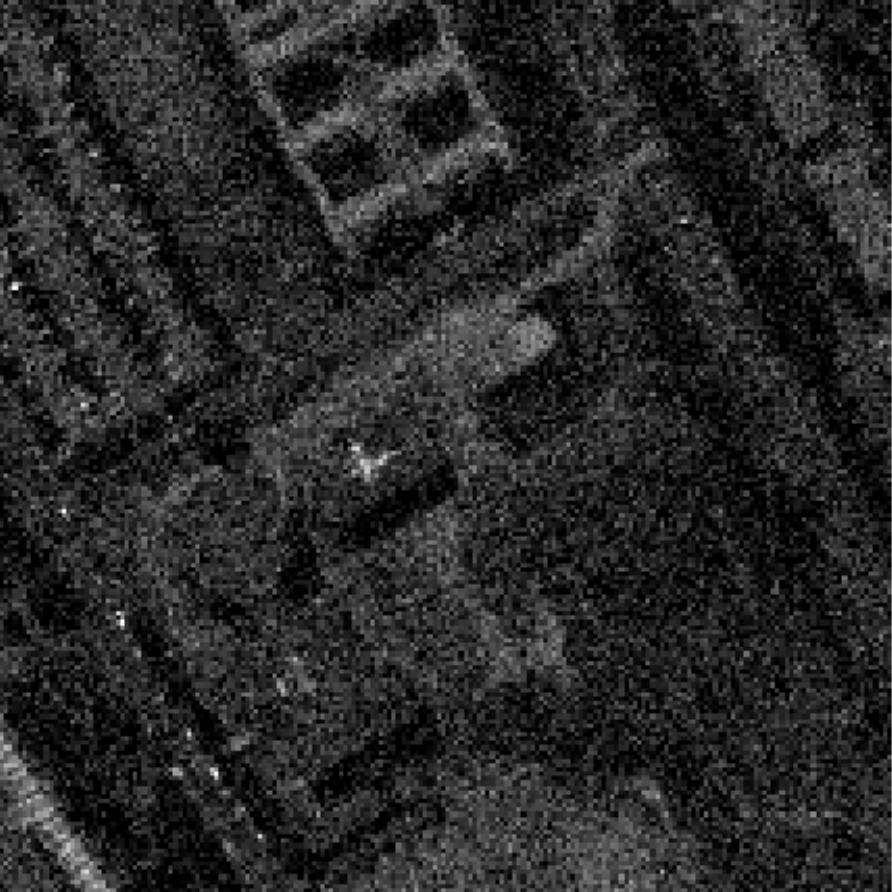} &
\includegraphics[width=0.155\textwidth]{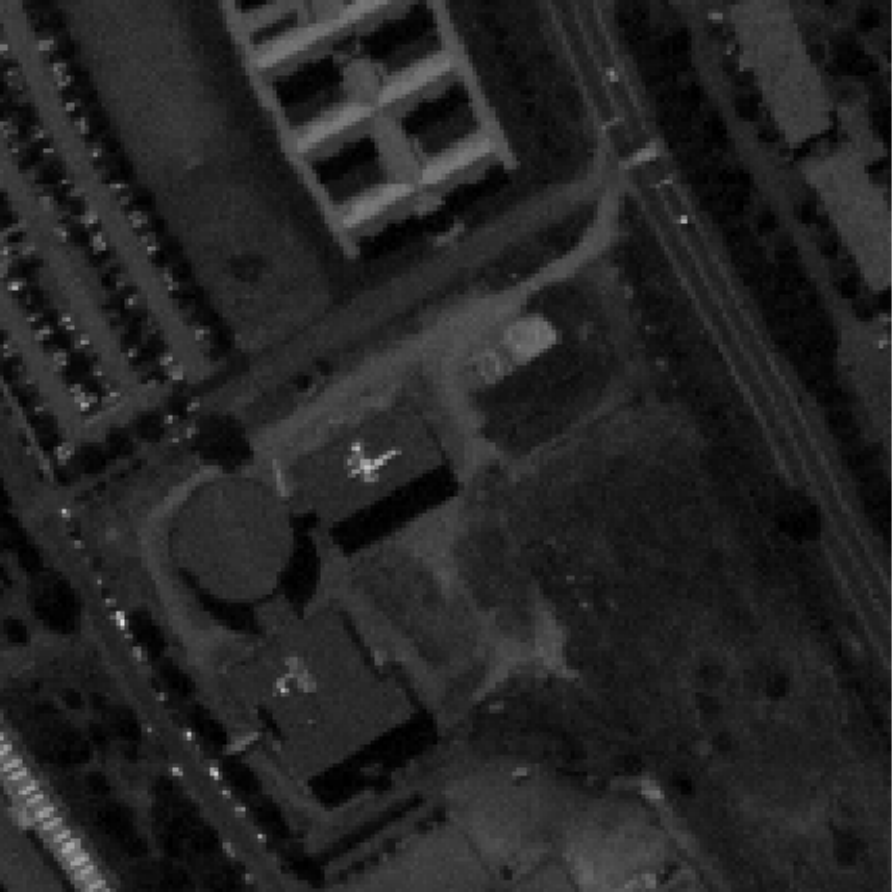} &
\includegraphics[width=0.155\textwidth]{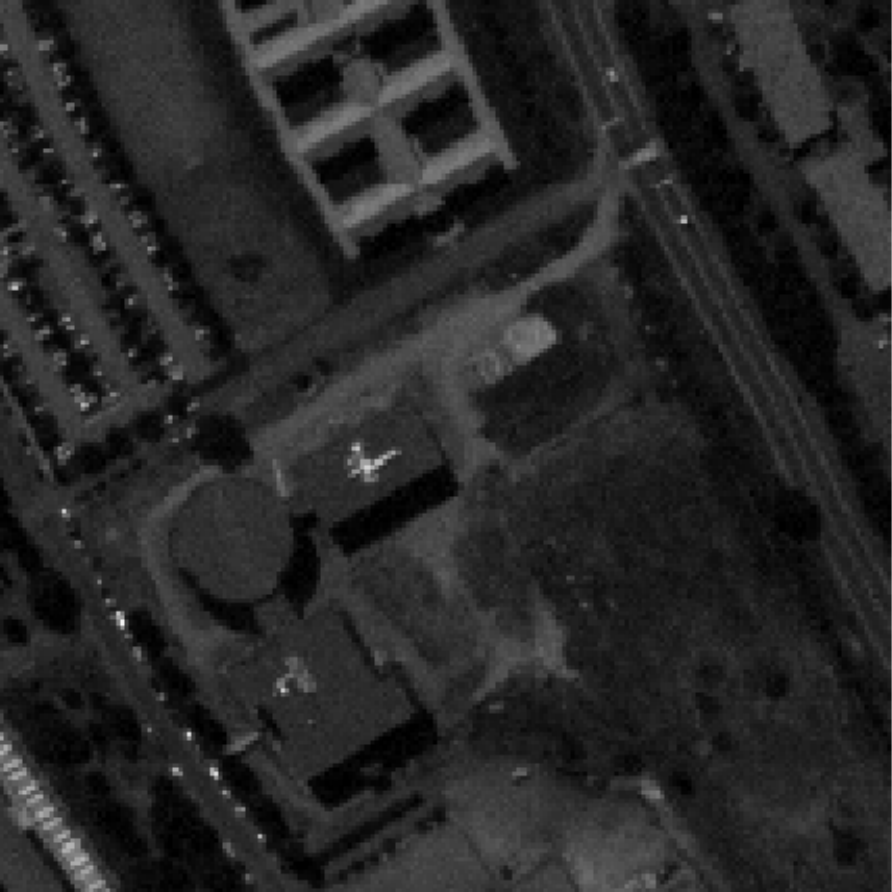} &
\includegraphics[width=0.155\textwidth]{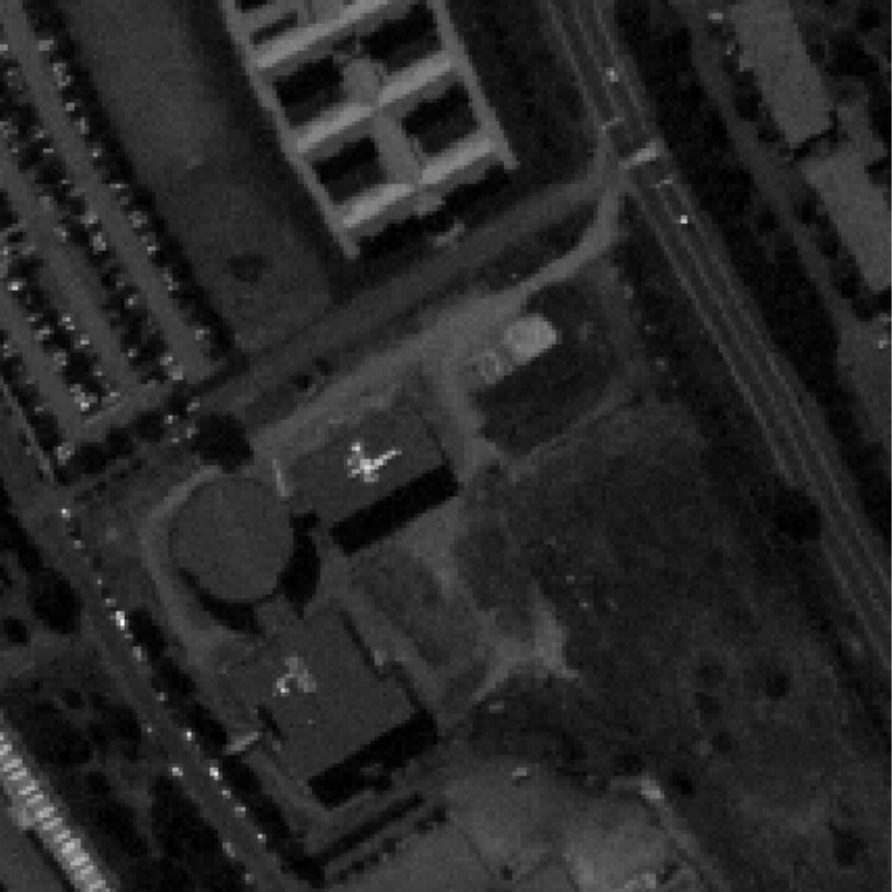} &
\includegraphics[width=0.155\textwidth]{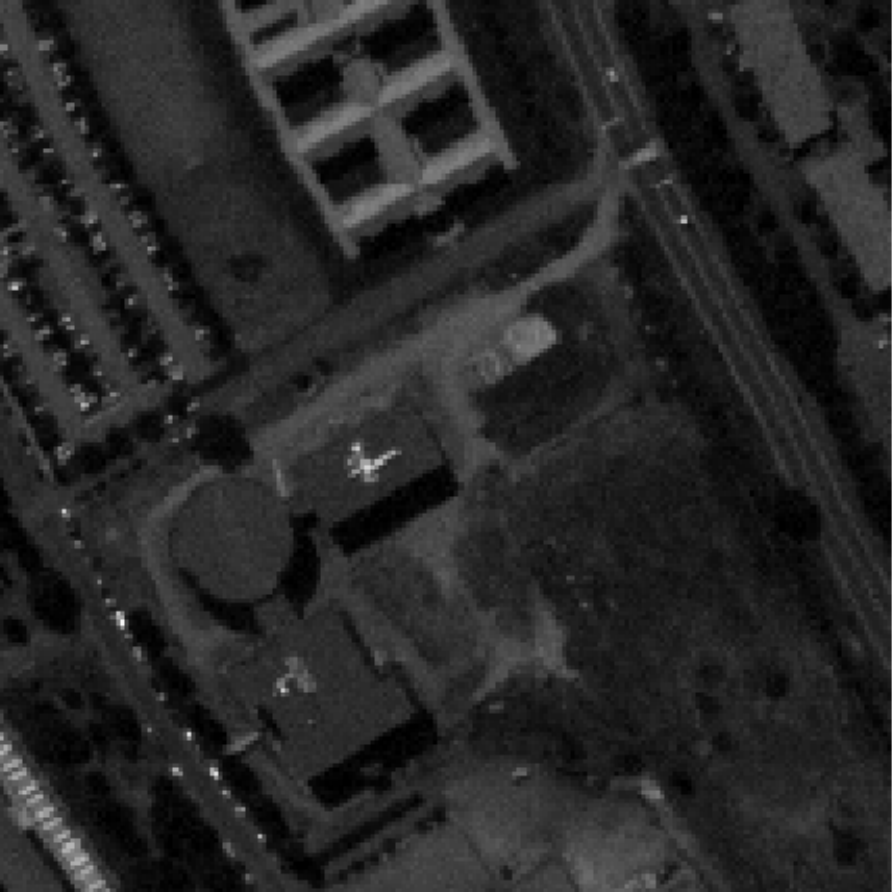} \\
\rotatebox{90}{\hspace{1.0em}error $\times5$} &
 &
\includegraphics[width=0.155\textwidth]{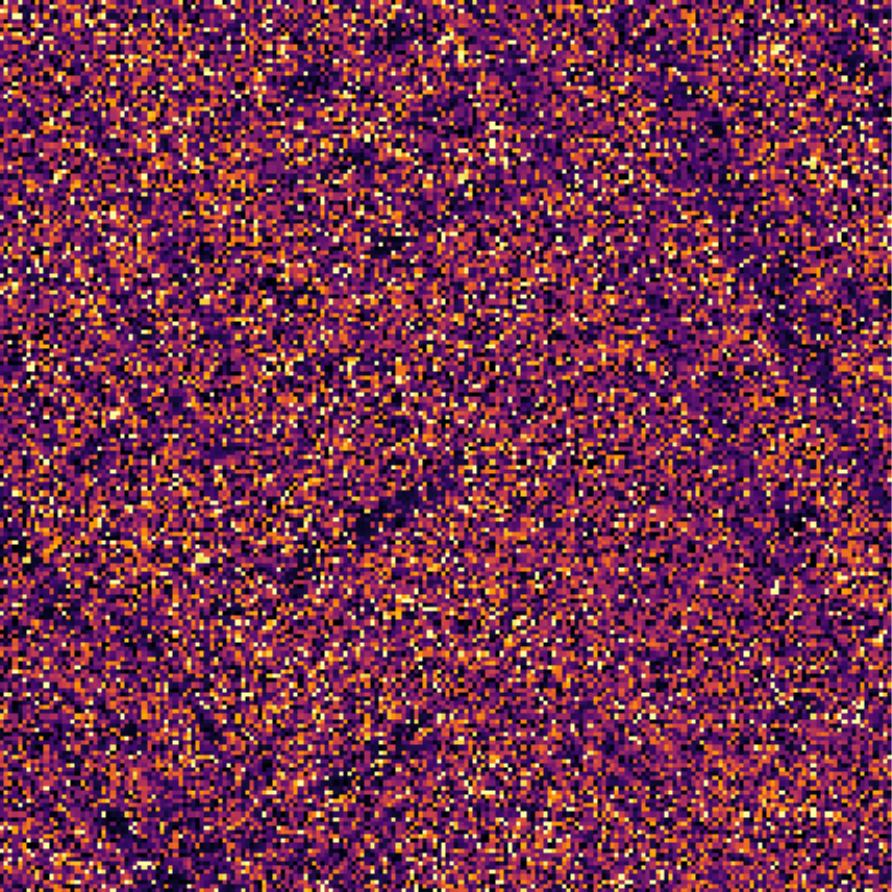} &
\includegraphics[width=0.155\textwidth]{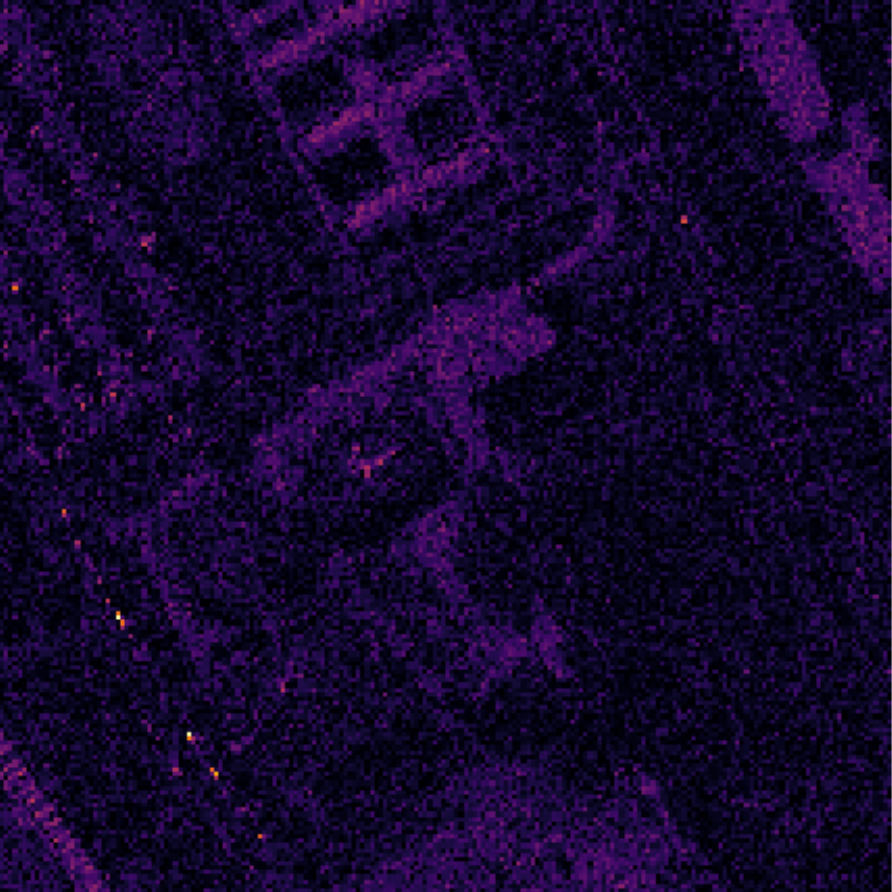} &
\includegraphics[width=0.155\textwidth]{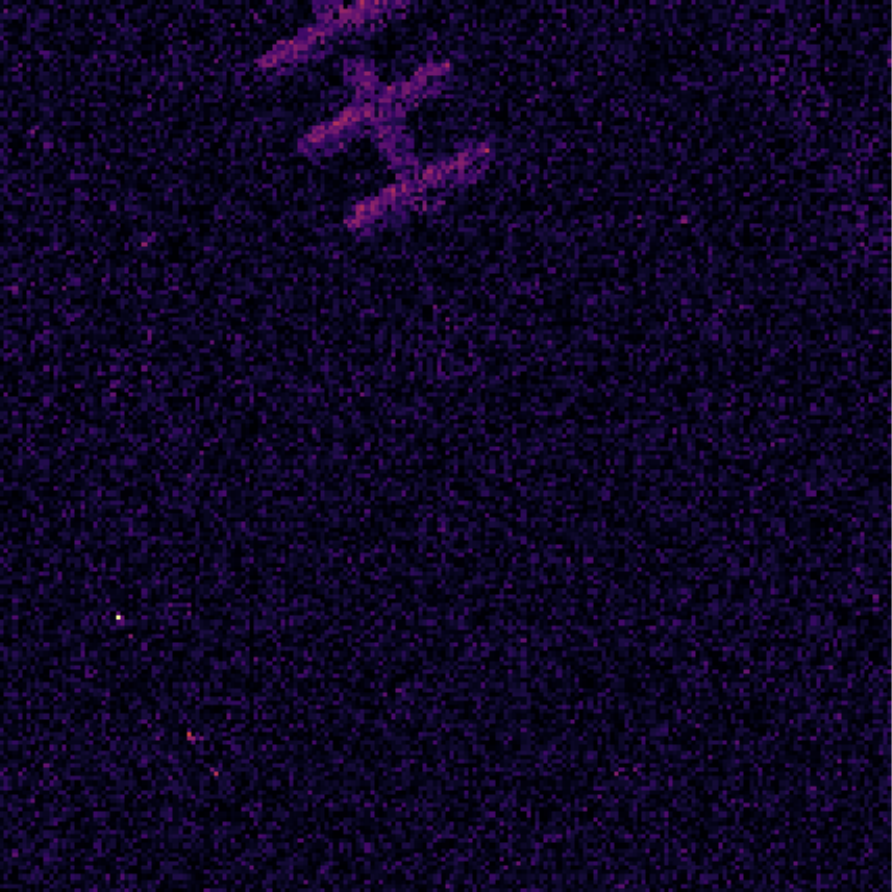} &
\includegraphics[width=0.155\textwidth]{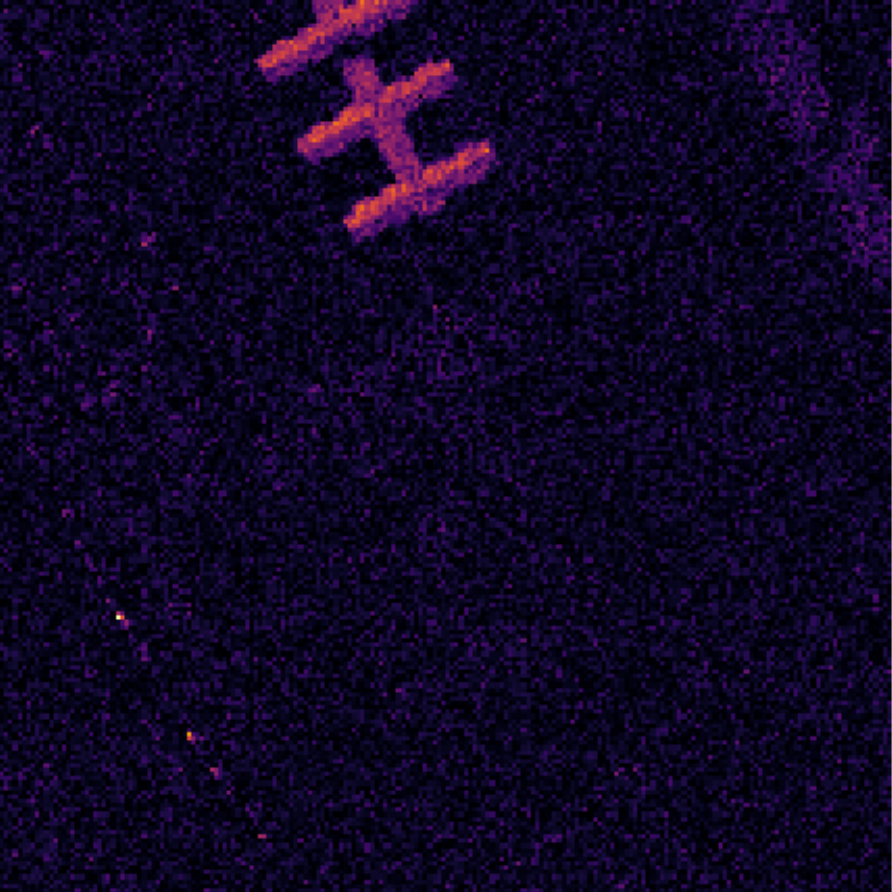} &
\includegraphics[width=0.155\textwidth]{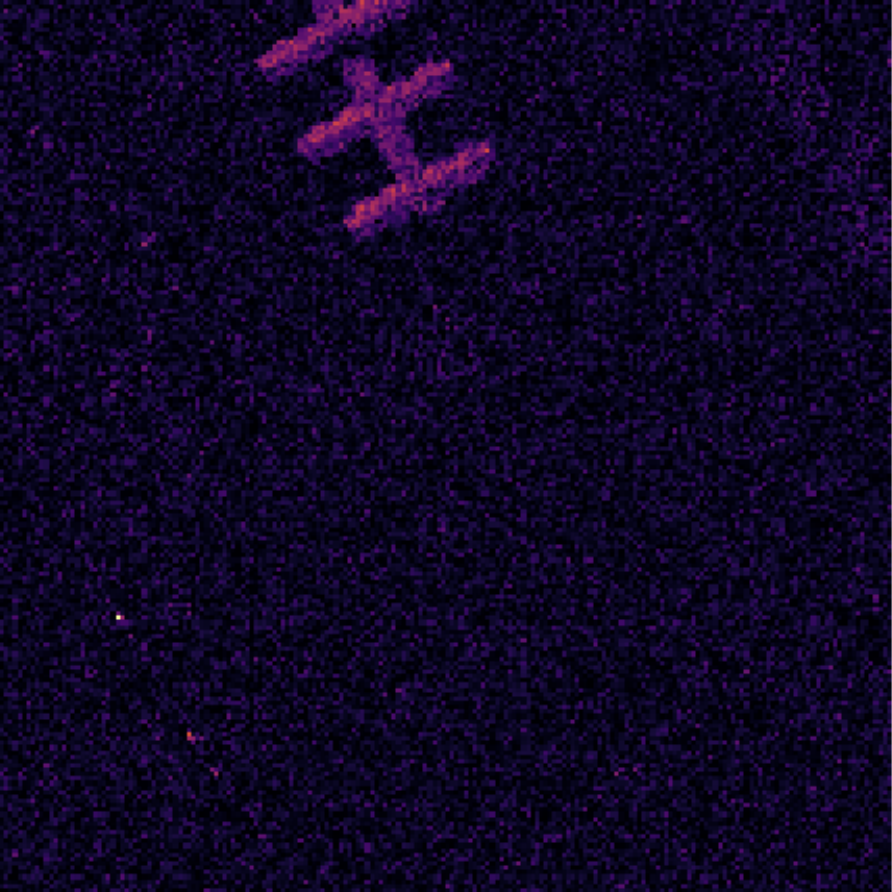}
\end{tabular}
\caption{Pavia University on the global unfolding at $\sigma=0.10$, shown in band 51 of 103.
The top row shows the reconstructions, and the bottom row shows the absolute errors on a common scale, amplified $\times5$.
The value above each panel is the MPSNR over all bands; those of the four shrinkage rules are the means in Table~\ref{tab:hsi}.}
\label{fig:residual-pavia}
\end{figure*}

\noindent\textit{Global unfolding.} The spectrum of the global Casorati matrix shows a sharp leading drop followed by a slow decay over hundreds of components, as shown in the supplementary material, so the signal gap of Assumption~\ref{assu:signal} is absent.
Theorem~\ref{thm:contraction} still gives the contraction, and Corollary~\ref{cor:no-gap} describes the fixed point.
Each cube is unfolded once with $\lambda=\sigma(\sqrt{HW}+\sqrt{B})$, and the iteration starts at the observation and runs to tolerance $10^{-8}$.
Table~\ref{tab:hsi} reports the results at $\sigma\in\{0.05,0.10,0.20\}$ with five noise realizations. 
SCAD and MCP still improve on NNM in all $45$ runs over the nine cells and five noise realizations, by $1.357$ and $1.529$\,dB on average, and the mean MPSNR ordering NNM $<$ SCAD $<$ MCP holds in all nine cells. 
Without the signal gap, however, WNNM attains the highest MPSNR among the four shrinkage rules in seven of the nine cells, the reverse of Table~\ref{tab:hsi-patchgroup}. 
Its weights retain less bias than those of NNM and suppress the tail more aggressively than those of SCAD and MCP, which pays off when the tail energy is not negligible. 
Fig.~\ref{fig:residual-pavia} shows the bias of NNM directly: its error spreads over the whole scene, as a bias on every retained component would, whereas the three weighted rules confine their error mainly to the high-contrast rooftop.
The main difference between the two experiments is thus whether the observation matrices carry a separated leading spectrum.

\begin{table*}[t]
\centering
\caption{MPSNR (dB) of hyperspectral denoising on the global unfolding, given as mean $\pm$ sample standard deviation over five noise realizations shared by all methods. 
HSDT-L is run from its released checkpoint without retraining. 
The best mean in each row is in bold, and ties at the displayed precision are bolded together.}
\label{tab:hsi}
\footnotesize
\begin{tabular}{llccccc}
\toprule
Scene & $\sigma$ & NNM & WNNM & SCAD & MCP & HSDT-L \\
\midrule
\multirow{3}{*}{Pavia U.}
& 0.05 & $37.10\!\pm\!0.01$ & $\mathbf{38.95\!\pm\!0.01}$ & $38.69\!\pm\!0.01$ & $38.83\!\pm\!0.01$ & $37.26\!\pm\!0.00$ \\
& 0.10 & $32.69\!\pm\!0.01$ & $34.64\!\pm\!0.01$ & $34.28\!\pm\!0.01$ & $34.56\!\pm\!0.01$ & $\mathbf{35.00\!\pm\!0.01}$ \\
& 0.20 & $28.20\!\pm\!0.01$ & $30.09\!\pm\!0.01$ & $29.90\!\pm\!0.01$ & $30.01\!\pm\!0.01$ & $\mathbf{32.20\!\pm\!0.01}$ \\
\midrule
\multirow{3}{*}{Indian Pines}
& 0.05 & $42.71\!\pm\!0.03$ & $43.69\!\pm\!0.01$ & $43.41\!\pm\!0.02$ & $\mathbf{43.69\!\pm\!0.01}$ & $40.17\!\pm\!0.05$ \\
& 0.10 & $39.58\!\pm\!0.03$ & $\mathbf{40.73\!\pm\!0.04}$ & $40.64\!\pm\!0.03$ & $40.70\!\pm\!0.03$ & $38.90\!\pm\!0.04$ \\
& 0.20 & $36.02\!\pm\!0.05$ & $37.42\!\pm\!0.06$ & $37.41\!\pm\!0.07$ & $\mathbf{37.44\!\pm\!0.07}$ & $37.08\!\pm\!0.03$ \\
\midrule
\multirow{3}{*}{Salinas}
& 0.05 & $43.72\!\pm\!0.01$ & $\mathbf{45.39\!\pm\!0.01}$ & $44.76\!\pm\!0.01$ & $45.26\!\pm\!0.01$ & $45.05\!\pm\!0.01$ \\
& 0.10 & $39.83\!\pm\!0.02$ & $41.47\!\pm\!0.01$ & $41.23\!\pm\!0.01$ & $41.36\!\pm\!0.01$ & $\mathbf{42.85\!\pm\!0.02}$ \\
& 0.20 & $35.76\!\pm\!0.04$ & $37.54\!\pm\!0.02$ & $37.51\!\pm\!0.02$ & $37.52\!\pm\!0.02$ & $\mathbf{40.26\!\pm\!0.03}$ \\
\bottomrule
\end{tabular}
\end{table*}

\noindent\textit{Established baselines.} LRMR, LRTV, and BM4D take the whole cube as input, so we compare them with the shrinkage rules on the global unfolding, which also processes the whole cube.
In a run separate from Table~\ref{tab:hsi}, on the full Indian Pines cube at $\sigma=0.10$, MCP attains the highest MPSNR, $40.93$\,dB, against $39.73$\,dB for LRTV, $37.20$\,dB for BM4D, and $33.14$\,dB for LRMR, and it also leads on a $200\times200$ crop of Salinas.
On a $200\times200$ crop of Pavia University, the cube with the least spectral redundancy of the three, BM4D is best, with WNNM and MCP within $0.3$\,dB of it. 
The reconstructions of the seven methods, the baselines at all three noise levels, and the residual maps of the multispectral and video cubes are given in the supplementary material.

\subsection{Non-i.i.d.\ Noise}
\label{sec:exp-noniid}

The preceding experiments use i.i.d.\ noise.
We now depart from it in two ways, through coherent contamination of synthetic matrices and through real sensor noise.

\noindent\textit{Coherent contamination.} Remark~\ref{rem:bound-vs-error} shows that, for noise aligned with the signal, the realized errors can order opposite to the bounds of Theorem~\ref{thm:bias-noise}.  
To test this effect, we take $(m,n,r)=(128,96,6)$ and $\|\boldsymbol{E}\|_2=1$ and mix normalized Gaussian noise with a rank-three coherent contaminant at target coherence $\vartheta\in[0,1]$, placed either in the signal subspace or orthogonal to it.  
At the threshold factor $\lambda/\|\boldsymbol{E}\|_2=1.05$ the tail is suppressed, and the folded-concave rules lead in both orientations.  
At factor $0.75$ they remove the bias of NNM under diffuse noise, with relative errors $0.138$ and $0.141$ against $0.183$, and lead clearly under orthogonal contamination, with $0.019$ and $0.026$ against $0.140$, whereas NNM is preferable under fully aligned contamination.  
Over the $66$ cells, NNM is best in $20$, namely the under-thresholded band at factor $0.35$ under aligned contamination, its diffuse half under orthogonal contamination, and the two most coherent aligned cells at factor $0.75$.  
As in the accuracy sweep of Section~\ref{sec:exp-accuracy}, the outcome is governed jointly by the threshold relative to the noise norm and by the orientation of the perturbation.

\noindent\textit{Real sensor noise.} On the CRVD benchmark~\cite{yue2020supervised}, whose noise is signal dependent, we apply the shrinkage rules to the global unfolding.
We select a single threshold factor on scenes 1--6 and evaluate the untouched scenes 7--11 without retuning.  The five-ISO mean MPSNR is $32.506$\,dB for NNM, $32.251$\,dB for WNNM, and $32.184$\,dB and $32.139$\,dB for SCAD and MCP (Table~\ref{tab:crvd-raw}).  
NNM is therefore the most accurate rule on average under real sensor noise.

\begin{table}[t]
\centering
\caption{Mean MPSNR (dB) on the held-out CRVD scenes 7--11 at each ISO.
A single threshold factor is selected on scenes 1--6 and kept fixed.
The Observation column gives the MPSNR of the noisy input.}
\label{tab:crvd-raw}
\footnotesize
\begin{tabular}{@{}lccccc@{}}
\toprule
ISO & Observation & NNM & WNNM & SCAD & MCP \\
\midrule
1600  & $38.566$ & $38.441$ & $\mathbf{38.615}$ & $38.571$ & $38.570$ \\
3200  & $35.156$ & $\mathbf{35.299}$ & $35.255$ & $35.189$ & $35.181$ \\
6400  & $31.981$ & $\mathbf{32.346}$ & $32.164$ & $32.046$ & $32.033$ \\
12800 & $28.076$ & $\mathbf{28.769}$ & $28.334$ & $28.255$ & $28.206$ \\
25600 & $26.319$ & $\mathbf{27.675}$ & $26.889$ & $26.860$ & $26.707$ \\
\midrule
Mean  & $32.019$ & $\mathbf{32.506}$ & $32.251$ & $32.184$ & $32.139$ \\
\bottomrule
\end{tabular}
\end{table}

\subsection{Comparison with a Learned Denoiser}
\label{sec:exp-learned}

HSDT-L~\cite{lai2023hybrid} couples the spatial and spectral dimensions and has $2094786$ parameters. 
We load the authors' released Gaussian-blind checkpoint, trained on $100$ ICVL images with $31$ bands, and supply no noise level at inference. 
Since our cubes have $103$--$204$ bands, we use the flexible spectral self-attention path defined in the original paper, so the evaluation is a blind zero-shot transfer across sensors.

\noindent\textit{Cross-sensor transfer.} Table~\ref{tab:hsi-vs-learned} compares the checkpoint with the shrinkage rules on the nonlocal patch groups of Table~\ref{tab:hsi-patchgroup} over a denser noise grid. 
MCP, which is given the noise level, attains the highest MPSNR of the five methods in every cell on Indian Pines ($200$ bands) and Salinas ($204$ bands), $14$ of the $21$ cells, and exceeds HSDT-L by $1.38$--$2.34$\,dB and $0.18$--$0.92$\,dB, respectively. 
On Pavia University ($103$ bands), HSDT-L exceeds the best shrinkage rule by $0.39$--$1.24$\,dB. 
The advantage therefore follows the spectral mismatch rather than the noise level, being present at every $\sigma$ on the two cubes furthest from the $31$-band training data and absent at every $\sigma$ on the closest. 
On the global unfolding, where the shrinkage rules lack the signal gap, the checkpoint is best in four of the nine cells of Table~\ref{tab:hsi}.

\begin{table}[t]
\centering
\caption{MPSNR (dB) on the central $144\times144$ crop of each cube, averaged over three noise realizations, with band counts in the row labels. 
The shrinkage rules run on nonlocal patch groups, and HSDT-L runs from its released checkpoint, trained on $31$ bands, without retraining. 
The rows at $\sigma\in\{0.050,0.100,0.150\}$ repeat entries of Table~\ref{tab:hsi-patchgroup}.
The best value in each row is in bold.}
\label{tab:hsi-vs-learned}
\footnotesize
\setlength{\tabcolsep}{4pt}
\begin{tabular}{@{}llccccc@{}}
\toprule
Scene (bands) & $\sigma$ & NNM & WNNM & SCAD & MCP & HSDT-L \\
\midrule
\multirow{7}{*}{Indian P. (200)} & 0.039 & $42.56$ & $42.31$ & $42.75$ & $\mathbf{42.84}$ & $40.50$ \\
& 0.050 & $41.99$ & $41.32$ & $42.27$ & $\mathbf{42.35}$ & $40.17$ \\
& 0.100 & $39.70$ & $36.11$ & $40.57$ & $\mathbf{40.64}$ & $38.55$ \\
& 0.118 & $38.96$ & $34.34$ & $40.05$ & $\mathbf{40.19}$ & $38.05$ \\
& 0.150 & $37.80$ & $31.77$ & $39.12$ & $\mathbf{39.44}$ & $37.27$ \\
& 0.196 & $36.58$ & $29.28$ & $37.65$ & $\mathbf{38.41}$ & $36.36$ \\
& 0.275 & $35.23$ & $26.52$ & $35.64$ & $\mathbf{36.55}$ & $35.17$ \\
\midrule
\multirow{7}{*}{Salinas (204)} & 0.039 & $44.30$ & $41.19$ & $44.64$ & $\mathbf{44.84}$ & $44.40$ \\
& 0.050 & $43.60$ & $39.58$ & $44.19$ & $\mathbf{44.31}$ & $44.13$ \\
& 0.100 & $41.09$ & $34.54$ & $42.40$ & $\mathbf{42.75}$ & $41.90$ \\
& 0.118 & $40.41$ & $33.32$ & $41.47$ & $\mathbf{42.17}$ & $41.25$ \\
& 0.150 & $39.39$ & $31.45$ & $40.09$ & $\mathbf{41.14}$ & $40.30$ \\
& 0.196 & $38.25$ & $29.36$ & $39.06$ & $\mathbf{39.86}$ & $39.26$ \\
& 0.275 & $36.83$ & $26.73$ & $37.69$ & $\mathbf{38.24}$ & $37.90$ \\
\midrule
\multirow{7}{*}{Pavia U. (103)} & 0.039 & $36.33$ & $36.20$ & $36.90$ & $36.92$ & $\mathbf{38.16}$ \\
& 0.050 & $35.60$ & $35.20$ & $36.45$ & $36.43$ & $\mathbf{37.52}$ \\
& 0.100 & $32.77$ & $30.89$ & $34.22$ & $34.50$ & $\mathbf{35.03}$ \\
& 0.118 & $31.97$ & $29.66$ & $33.38$ & $33.85$ & $\mathbf{34.31}$ \\
& 0.150 & $30.76$ & $27.85$ & $32.34$ & $32.84$ & $\mathbf{33.23}$ \\
& 0.196 & $29.41$ & $25.80$ & $30.95$ & $31.42$ & $\mathbf{32.01}$ \\
& 0.275 & $27.73$ & $23.19$ & $29.53$ & $28.79$ & $\mathbf{30.45}$ \\
\bottomrule
\end{tabular}
\end{table}

\noindent\textit{Matched-band comparison.} On five predeclared CAVE
scenes~\cite{yasuma2010generalized} at the native $31$ bands of the checkpoint,
we use central $256\times256$ crops, one noise realization, and
$\sigma\in\{0.004,0.008,0.016,0.024,0.031,0.039,0.05\}$, apply the shrinkage rules
to the global unfolding, and select the parameter of each rule in each cell.
The released checkpoint is blind, and its training schedule uses noise no
smaller than $10/255\approx0.039$, whereas a rule that is given the noise level
shrinks toward the identity as the noise vanishes.  MCP attains the highest
MPSNR of the five methods in $11$ of the $35$ cells.  It leads on all five
scenes at $\sigma=0.004$, by $3.98$--$11.67$\,dB over HSDT-L, on four of the five
at $\sigma=0.008$, and up to $\sigma=0.024$ on the most textured scene,
\texttt{cloth}.  On that scene the output of the checkpoint is nearly flat in
$\sigma$, moving only from $39.74$ to $39.46$\,dB between $\sigma=0.004$ and
$0.016$, while MCP reaches $51.40$\,dB at $\sigma=0.004$.  From $\sigma=0.031$
on, the checkpoint is best on every scene and leads the best training-free rule
by up to $9.61$\,dB at $\sigma=0.05$.

\subsection{Cost and Sensitivity}
\label{sec:exp-cost}
 
For the largest global hyperspectral matrix, the SVD and the reconstruction take $3.74$\,s on a single-threaded CPU, of which $3.51$\,s is the SVD, and the shrinkage steps of NNM, SCAD-AWNNM, and MCP-AWNNM differ by less than $0.8$\,ms.  
The folded-concave updates therefore add negligible cost once the SVD has been computed. 
A sensitivity sweep over $468$ configurations shows that the threshold factor matters far more than the concavity parameter and the initialization.  
Changing the factor from $1$ to $0.875$ or $1.125$ changes the PSNR of the whole cube, averaged over the nine global hyperspectral cells, by $-0.898$ and $-0.312$\,dB for SCAD and by $-1.802$ and $-0.243$\,dB for MCP, whereas varying $a$ from $2.1$ to $7$ changes it by at most $0.159$\,dB.

%% file: sec/6_Conclusion.tex
\section{Conclusion}
\label{sec:conclusion}

In this paper, we analyzed adaptive singular value shrinkage through the maximum concavity $L_p$ of the folded-concave penalty.
For $L_p<1$, we proved that each AWNNM iteration reduces the distance to the fixed point to at most $L_p$ times its previous value, whatever the matrix size.
A smaller maximum concavity thus gives faster convergence.
Strong convexity then identifies this fixed point as the unique minimizer, and the objective approaches its minimum with rate $L_p^{2}$ per step.
Under a minimum signal strength condition, this minimizer is the oracle estimator $\boldsymbol{Y}_r$.
A bias--noise decomposition further shows that folded-concave weights remove the bias $\sqrt r\,\lambda$ of NNM at the price of a lower tail threshold $\lambda/2$, so their advantage depends on how much noise energy the tail carries.

In our synthetic experiments, the iteration attains the predicted rates and loses its unique fixed point at $L_p=1$.
On hyperspectral patch groups, where grouping separates the leading spectrum, SCAD and MCP improve on both NNM and WNNM on all three metrics in every cell.
Their MPSNR margin over NNM grows with $\sigma$, as the removed bias $\sqrt r\,\lambda$ does.
On the global unfolding, WNNM is the most accurate shrinkage rule in seven of the nine cells, and under the real sensor noise of CRVD, NNM is the most accurate on average.
The first setting lacks the signal gap of the oracle analysis, and the second departs from the i.i.d.\ noise model of the oracle rate.
A learned denoiser trained on $31$-band data is more accurate on the $103$-band cube and on $31$-band scenes except at the lowest noise levels, whereas MCP is more accurate on the $200$- and $204$-band cubes.

In future work, we will extend the analysis from a fixed matrix and the exact update to the grouping and aggregation steps of a complete denoiser.